\documentclass{article}
\usepackage{iftex}
\ifPDFTeX\pdfoutput=1\fi
\usepackage{arxiv}

\setcitestyle{authoryear,open={(},close={)},citesep={;}}
\renewcommand{\cite}{\citep}

\usepackage{xcolor}
\usepackage{textcomp}
\usepackage{caption}
\usepackage{subcaption}
\usepackage{tabularx}
\usepackage{enumitem}
\usepackage{placeins}
\usepackage[most]{tcolorbox}
\usepackage{fvextra}
\usepackage{titletoc}
\usepackage[ruled]{algorithm2e}
\usepackage[capitalize,noabbrev]{cleveref}

\usepackage{amsfonts,bm}

\usepackage{cancel}

\providecommand{\predictor}{}
\renewcommand{\predictor}{predictor\xspace}
\newcommand{\predictors}{predictors\xspace}
\newcommand{\tpredictor}{thoughtful predictor\xspace}
\newcommand{\tpredictors}{thoughtful predictors\xspace}
\newcommand{\lpredictor}{thoughtless predictor\xspace}
\newcommand{\thinker}{thinker\xspace}
\newcommand{\thinkers}{thinkers\xspace}
\newcommand{\ourmethod}{TRIP\xspace}
\newcommand{\ourmethodfull}{Thoughtful ReInforcement Pretraining\xspace}
\newcommand{\warmstart}{warmstart\xspace}

\newcommand{\cptstd}{CPT without thoughts}
\newcommand{\Cptstd}{CPT without thoughts}
\newcommand{\cptthink}{CPT with thoughts}
\newcommand{\Cptthink}{CPT with thoughts}
\newcommand{\rlthink}{RL on thoughts}
\newcommand{\Rlthink}{RL on thoughts}
\newcommand{\cptthinkR}[1]{Round-#1 \cptthink}
\newcommand{\rlthinkR}[1]{Round-#1 \rlthink}
\newcommand{\rlthinkL}[1]{\Rlthink, Round #1}

\newcommand{\subsetnote}{Validation losses are reported on a fixed subset of chunks for efficiency (\S\ref{app:exp:eval}).}

\newcommand{\dem}{data efficiency multiplier}

\newcommand{\basemodel}{Qwen3-4B-Base}
\newcommand{\postmodel}{Qwen3-4B}
\newcommand{\statml}{stat.ML arXiv}
\newcommand{\humanities}{peS2o humanities}

\definecolor{predcolor}{rgb}{0.00, 0.40, 0.65}
\definecolor{thinkcolor}{rgb}{0.70, 0.35, 0.10}
\definecolor{rlcolor}{RGB}{242, 160, 112}

\newcommand{\gtheta}{{\color{predcolor}\theta}}

\newcommand{\gphi}{{\color{thinkcolor}\phi}}

\newcommand{\qP}{q_{\phi}}
\newcommand{\pT}{p_{\theta}}

\newcommand{\pTg}{p_{\gtheta}}
\newcommand{\qPg}{q_{\gphi}}
\newcommand{\chunk}[1]{c_{#1}}
\newcommand{\prefix}[1]{c_{<#1}}
\newcommand{\Dtrain}{\mathcal{D}_{\mathrm{train}}}
\newcommand{\Dval}{\mathcal{D}_{\mathrm{val}}}
\newcommand{\DRL}{\mathcal{D}_{\mathrm{RL}}}
\newcommand{\lstandard}{\ell_{\mathrm{standard}}(\theta; x)}
\newcommand{\lthink}{\ell_{\mathrm{thoughtful}}(\theta, \phi; x)}
\newcommand{\Lstandard}{\mathcal{L}_{\mathrm{standard}}(\theta; \mathcal{D})}
\newcommand{\Lthink}{\mathcal{L}_{\mathrm{thoughtful}}(\theta, \phi; \mathcal{D})}
\newcommand{\Lthinktrain}{\mathcal{L}_{\mathrm{thoughtful}}(\theta, \phi; \Dtrain)}

\providecommand{\res}[1]{{\color{black}\textbf{#1}}}

\providecommand{\tok}[1]{\texttt{<|\detokenize{#1}|>}}
\providecommand{\edph}[1]{\textcolor{blue1}{\textit{#1}}}
\tcbset{edcode/.style={breakable,enhanced,colback=gray!8,colframe=gray!30,boxrule=0.5pt,
  arc=2pt,left=4pt,right=4pt,top=2pt,bottom=2pt}}

\definecolor{thinkerBase}{HTML}{7a7974}
\definecolor{thinkerRLa}{HTML}{d0541c}
\definecolor{thinkerRLb}{HTML}{86320a}
\tcbset{exbox/.style={enhanced,boxrule=0.5pt,arc=2pt,left=4pt,right=4pt,top=3pt,bottom=3pt,
  toptitle=1.5pt,bottomtitle=1.5pt,fonttitle=\bfseries\scriptsize,before skip=4pt,after skip=4pt}}
\newtcolorbox{thoughtbox}[3][]{exbox,colback=white,colframe=#2,title={#3},fontupper=\scriptsize,#1}
\newtcolorbox{doctextbox}[2][]{exbox,colback=gray!8,colframe=gray!35,coltitle=black,title={#2},#1}
\newcommand{\thoughtomit}[1]{\textcolor{gray}{\emph{\ldots\ #1 tokens omitted \ldots}}}

\newcommand{\E}{\mathbb{E}}

\definecolor{green1}{rgb}{0.01, 0.62, 0.45}
\definecolor{green2}{rgb}{0.01, 0.50, 0.36}
\definecolor{blue1}{rgb}{0.00, 0.45, 0.70}
\definecolor{purple1}{rgb}{0.68, 0.45, 0.63}
\hypersetup{
    colorlinks=true,
    citecolor=blue1,
    linkcolor=green1,
    urlcolor=purple1
}

\newcommand{\equalcontrib}{\textsuperscript{*}}

\title{
    Thoughtful Prediction for Data-Efficient Pretraining
}
\author{
    {\large Jack Hsieh\equalcontrib, Neil Band\equalcontrib, Tengyu Ma, Tatsunori Hashimoto}\\
    {\large Stanford University}\\
    {\texttt{\{jhsiehca, nband, tengyuma, thashim\}@stanford.edu}}
}

\date{}

\begin{document}
\maketitle

\begingroup
\renewcommand{\thefootnote}{*}
\footnotetext{Equal contribution.}
\endgroup

\begin{abstract}
As the supply of compute has outpaced the growth of the human-written web, continued scaling of language model pretraining requires data-efficient algorithms that learn more from a corpus. The objective of compressing documents through next-token prediction has been highly successful, but makes each prediction with a fixed amount of computation. Prior works have considered applying reasoning reinforcement learning (RL) to pretraining as a data efficiency intervention, optimizing chain-of-thought to unroll challenging next-token predictions and hence learn more from a given document.
However, these methods have required complex interventions to combat instability in text prediction rewards and have not outperformed standard continued pretraining (CPT) in compressing text. We introduce \ourmethod{} (\ourmethodfull{}), which first warmstarts a text prediction reward model with CPT, teaching it to robustly condition on thoughts.
This enables a simple, stable pretraining algorithm that alternates between reasoning RL and CPT using thoughts. 
In data-constrained CPT on a corpus of machine learning papers, \ourmethod{} matches standard CPT given \res{1.94}$\times$ more tokens.
We observe favorable scaling along the axes of unique token count, parameter count, and optimization steps, matching standard CPT given \res{3}$\times$ more unique tokens at 8B parameters.
Our results suggest a path to scaling data-constrained pretraining by directly optimizing reasoning for compression.
\end{abstract}

\section{Introduction}
\label{sec:introduction}

Progress in the field of language modeling over the past half-decade has been driven largely by the paradigm of pretraining with next-token prediction \citep{radford2019gpt2,brown2020gpt3,openai2023gpt4,deepseekai2024v3}.
One way to understand its success is through compression; a model that assigns higher likelihood to a document can encode it in fewer bits \citep{huffman1952method,witten1987arithmetic,deletang2023compression}.
To better predict a document, or equivalently, to better compress it, a model must capture more of the structure that produced it.
Indeed, the ability of a pretrained LLM to compress web text has correlated strongly with its downstream task performance and hence encourages further scaling \citep{gadre2024scaling,thrush2024perplexity,huang2024compression, openai2026perplexity}.

Yet while the availability of compute grows rapidly, the stock of high-quality internet data grows only slowly.
This \emph{data wall} \citep{villalobos2022runoutofdata,muennighoff2023dataconstrained} has led frontier pretraining runs to epoch many times on high-quality domains \citep{kimiteam2026kimik2openagentic, mai2026frontier}, and necessitates algorithms which extract more from each available document \citep{yang2024entigraph, ruan2025bolt, kim2025infinitecompute, prabhudesai2025diffusion, ni2025diffusionsuperdata, kim2026megadocs}.

To learn more from limited data, we look to the success of reasoning reinforcement learning (RL) in post-training \citep{openai2026openaio1card,guo2025r1}.
By teaching an LLM to decompose challenging tasks into simpler step-by-step predictions, reasoning RL on strong base models has enabled frontier applications such as agentic coding \citep{anthropic2026fablemythos52,anthropic2026opus55}, mathematical research \citep{openai2026academic,openai2026navierstokes}, and knowledge work \citep{openai2026astra}.
Upstream, standard pretraining with next-token prediction performs only a single forward pass with fixed computation, limiting the model's ability to learn from challenging tokens \citep{bachmann2024pitfalls, li2024chain, nagarajan2025roll}.
If the model could unroll this hard prediction into a sequence of easier natural language steps, it could potentially mine richer structure from the same document.

In this work, we focus on developing a simple, minimal pretraining objective that uses and optimizes reasoning in the service of compression.
Prior work on RL pretraining \citep{zelikman2024quietstar,ruan2025bolt, hatamizadeh2025rlp} optimizes reasoning using a scheme we refer to as \emph{thoughtful prediction}, in which a model serves two roles: a \predictor{} and a \thinker{}.
Given a context, the \thinker{} first writes a chain-of-thought about what comes next.
The \predictor{} then conditions on that chain-of-thought and the context to predict the next tokens (\cref{fig:thoughtful-prediction}).
These works have not focused on compression as the core goal, and do not achieve better compression than standard continued pretraining (CPT) without thoughts.
Hence, it remains unclear whether there is a simple pretraining objective that optimizes thoughts to improve compression.

We introduce \ourmethod{} (\ourmethodfull{}), a minimal pretraining algorithm for thoughtful prediction.
We identify a key challenge that has led to complex RL pretraining methods with careful initialization and auxiliary heads \citep{zelikman2024quietstar}
or EMA teachers \citep{hatamizadeh2025rlp}: the \predictor{} is initially a poor and unstable reward function for the \thinker{}.
Our algorithm first warmstarts the \predictor{} with CPT, training it to predict future tokens given a thought written by the initial \thinker{}. 
We then freeze the \predictor{} and use its likelihood rewards to train the \thinker{} with RL. 
The improved \thinker{} supplies fresh thoughts for another phase of CPT on the same corpus, and so on.
These steps perform coordinate ascent on a lower bound of the document log-likelihood \citep{tang2025jepo,kwiatkowski2026likelihood}, so both roles are trained for the same unified compression objective.

\textbf{Our contributions.}~~~
We provide a simple algorithm for RL pretraining, demonstrate that models pretrained to think under data constraints can better compress held-out documents, and observe favorable scaling along the axes of unique token count, model parameters, and algorithm steps.
Our contributions are as follows:
\begin{itemize}[topsep=0pt,leftmargin=4mm]
    \setlength\itemsep{0.08mm}
    \item We propose \ourmethod{} (\ourmethodfull{}), which unifies pretraining and reasoning RL into a single phase with one objective: to best compress a given corpus.
    We identify a key challenge leading to complexity in prior algorithms, a weak initial reward function, and find that warmstart through continued pretraining (CPT) enables a greatly simplified algorithm.
    \item These simplifications enable a study of the scaling behavior of RL pretraining.
    We adopt the setting of data-constrained CPT on machine learning and humanities research papers, measuring how well the model compresses held-out documents when it thinks as it predicts.
    \ourmethod{} matches the validation loss of a standard CPT baseline with tuned epoching and replay trained on \(1.94\times\) more unique tokens from the target domain (\S\ref{sec:results:main}).
    \item Both the gains and the stability of RL improve with scale: increasing the training corpus from 40M to 80M and 160M tokens, or the model size from 4B to 8B parameters, yields larger gains from the RL phase and allows RL to run stably for longer, with the 8B model matching standard CPT given \res{3}$\times$ more tokens (\S\ref{sec:results:scaling}).
    Moreover, data efficiency scales with additional steps of \ourmethod{}; a second round of RL and CPT in the 40M-token, 4B parameter setting further lowers loss to match standard CPT given \res{2.36}$\times$ more tokens (\S\ref{sec:results:round2}).    
\end{itemize}

By introducing a simple RL pretraining recipe that scales well to modest token and parameter counts, we hope to enable studies that characterize the scaling laws of RL pretraining.
Future work could also investigate how reasoning learned through RL pretraining transfers to downstream tasks.

\section{Related Work}
\label{sec:related_work}

\textbf{Learning to reason on general text.}~~~To sidestep the laborious curation of RL post-training environments, many works seek to mine RL tasks from raw pretraining documents.
One line of work prompts LLMs to write document-grounded questions with verifiable answers \citep{yuan2025naturalreasoning,ma2025generalreasoner,akter2025crossthink,cen2025webscalerl} or grading rubrics \citep{li2026ares,huang2026pop}, or converts masked spans of text into multiple-choice questions \citep{lu2026goldengoose}.
Other works reward reasoning directly by how well it predicts general text.
Some reward a predicted next token or segment by exact match \citep{dong2025rpt,tian2025rmt,xing2025pretrainzero} or by a judge's assessment against the true text \citep{li2025rlpt,tan2026selfimprovingpt}.

Closest to our work are Quiet-STaR \citep{zelikman2024quietstar} and RLP \citep{hatamizadeh2025rlp}, which reward thoughts with the log-likelihood of the tokens that follow.
These works evaluate on downstream benchmarks, but do not report an improvement in held-out likelihood on a text corpus over a baseline continually pretrained on the same data.
Quiet-STaR reports difficulties with instability and with the model learning to ignore its thoughts, necessitating a mixing head that interpolates between standard and thoughtful prediction.
Notably, in both Quiet-STaR and RLP, the thoughts are scored by a \predictor{} that has not been trained to condition on them. 
In our setup, this leads the thoughts to quickly collapse in length and become uninformative, and underperforms compared to prediction without thoughts (\S\ref{app:controls:untrained}), a previously observed phenomenon in log-likelihood RL \citep{kwiatkowski2026likelihood}.
In addition, in RLP, the \predictor{} is never trained to preserve its next-token prediction capability as its parameters receive policy gradient updates. Our instantiation of this approach leads to thought collapse (\S\ref{app:controls:rlp}).
In pursuit of a more stable objective that enables RL for thousands of steps with thousands of reasoning tokens, we find that warmstarting the predictor to condition on thoughts stabilizes RL. 
We alternate RL with training the predictor to use thoughts, and show that this achieves lower validation loss than tuned CPT both with and without thoughts.

\textbf{Likelihood-based rewards in post-training.}~~~RL with verifiable rewards has been highly successful in math, logic, and coding \citep{zelikman2022star,shao2024deepseekmath,lambert2024tulu3,guo2025r1}, but does not naturally extend to less verifiable domains, where LLM judges are prone to reward hacking \citep{mahmoud2026rewardhacking,gandhi2026dialogue}.
An emerging alternative in post-training rewards reasoning by the likelihood of a reference answer under a text-prediction model \citep{tang2025jepo,zhou2025verifree,yu2025rlpr,liu2025nover,xu2025dro,wang2026nrt,piao2026generalthinker,kwiatkowski2026likelihood,viteri2026markovian}. 
JEPO \citep{tang2025jepo} improves held-out log-likelihood over fine-tuning without thoughts on math proofs through an objective that jointly trains the predictor and thought generator. \citet{gandhi2026dialogue} improve held-out likelihood over fine-tuning without thoughts on human dialogue traces. VR-CLI \citep{gurung2025vrcli} learns plans that slightly improve the log-likelihood of a story's next chapter under a frozen next-chapter generator.
\citet{kwiatkowski2026likelihood} find that for long-form, unverifiable answers, thoughts collapse to a few tokens. 
They also observe that a warmstart phase stabilizes RL (their Appendix D, Figure 13), but still observe collapse in thought length and  fail to improve likelihood over fine-tuning.
These works apply RL to curated, pre-formatted tasks in post-training, where the likelihood of the reference is a surrogate for downstream task performance.
We instead develop a simple likelihood-based RL algorithm for pretraining on a given corpus, where the likelihood of the true continuation is itself the pretraining objective.
We believe that likelihood-based RL in post-training is relatively stable because, through prior SFT and reasoning RL, post-trained models already competently condition their answer predictions on their produced chains-of-thought. This is not true in pretraining, which may explain our finding that warmstart of the predictor is critical.

\textbf{Pretraining data efficiency.}~~~An emerging body of work investigates data-efficient algorithms for language model pretraining, including classical machine learning approaches such as epoching \citep{muennighoff2023dataconstrained,xue2023repeat}, regularization, and ensembling \citep{kim2025infinitecompute}, and alternative objectives based on diffusion \citep{prabhudesai2025diffusion,ni2025diffusionsuperdata} and energy-based models \citep{gladstone2025ebt}.
Of particular interest are methods that use the capabilities of existing strong LLMs to extract more from the same text by training on synthetic rephrasings of web documents \citep{maini2024wrap,su2025nemotroncc,nguyen2025recyclingweb,datologyai2025beyondweb,kang2025demystifying,qin2025syntheticscaling,niklaus2026finephrase} or on synthetic text relating entities or documents \citep{yang2024entigraph,yang2025sbp}.
Close to our work are Megadocs \citep{kim2026megadocs} and BoLT \citep{ruan2025bolt}, which improve data efficiency by inserting generated thoughts between segments of real text, reasoning about their relationship.
Like these methods, we use discrete reasoning to better compress a fixed corpus.
However, our thoughts predict the text that follows rather than interpolate between spans of it, which allows us to improve them with RL; to our knowledge, we are the first to demonstrate that RL at pretraining time improves validation loss on a target corpus.

\section{\ourmethod{}}
\label{sec:method}

We focus in this work on designing a minimal RL  pretraining algorithm for data efficiency, which optimizes reasoning to break down challenging next-token predictions and learn more from each document.
Given a token-limited training corpus \(\Dtrain\), we adopt the usual goal of pretraining and seek to minimize negative log-likelihood (NLL) on a held-out i.i.d. validation set \(\Dval\).

Compared to standard pretraining which predicts each token in a single forward pass, RL pretraining lets a model reason in natural language before it predicts each short span of text \citep{zelikman2024quietstar, ruan2025bolt, hatamizadeh2025rlp}.
We term this scheme \emph{thoughtful prediction}.
The generative process of thoughtful prediction decomposes into two roles:
a \thinker{} reads the document so far and writes a thought about what comes next, and a \predictor{} then predicts the next span, conditioned on both the document and the thought.

To work towards a minimal RL pretraining algorithm, we first contrast standard prediction (\S\ref{sec:method:chunked}) with thoughtful prediction (\S\ref{sec:method:thoughtful}). 
Then we present \ourmethod{}, which begins with a warmstart CPT phase that prepares the \predictor{} for its role as the \thinker{} policy's reward model (\S\ref{sec:method:trainalgo}).
This warmstart allows us to eschew complications of prior RL pretraining pipelines and enables us to study the scaling of RL pretraining in \S\ref{sec:results}.

\subsection{Standard next-token prediction}
\label{sec:method:chunked}
Let $x$ be a document from a corpus $\mathcal{D}$, with tokens \(x_t\) for \(1 \leq t \leq T\). 
The standard autoregressive \predictor{} $\pT$ yields an NLL for document \(x\),
\begin{equation}
  \lstandard := - \log \pT(x) = 
    - \sum_{t=1}^T 
     \log \pT\big(x_t \mid x_{<t}\big).
\end{equation}

Standard pretraining trains and evaluates on the dataset NLL $\Lstandard := \E_{x \sim \mathcal{D}} [\lstandard]$.

\subsection{Thoughtful prediction}
\label{sec:method:thoughtful}
Thoughtful prediction allows a model to reason before it predicts each chunk of a document.
We first define this notion of chunking, and then provide the generative model and its objective.

\begin{figure}[t]
  \centering
  \includegraphics{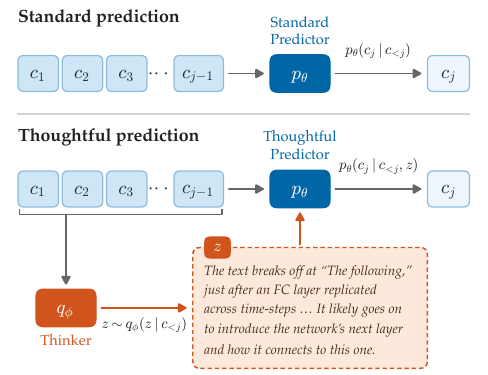}
  \caption{
  \textbf{\textit{Standard} versus \textit{thoughtful} prediction of a chunk.}
  In standard prediction, the \predictor{} \(\pT\) predicts the next chunk \(\chunk{j}\) directly from the preceding chunks \(\prefix{j}\).
  In thoughtful prediction, a \thinker{} \(\qP\) first reads \(\prefix{j}\) and samples a natural language thought \(z\). 
  The \tpredictor{} \(\pT\) then predicts \(\chunk{j}\) conditioned on both \(\prefix{j}\) and \(z\).
  }
  \label{fig:thoughtful-prediction}
\end{figure}

\paragraph{Document chunking.}
We partition the tokens of document $x$ into $J$ contiguous chunks $\chunk{1}, \dots, \chunk{J}$, each of size $K$.
We write $\prefix{j}$ to denote the chunks before chunk $j$. 
For \emph{standard} prediction, the per-document loss may be equivalently written in terms of chunks (\cref{fig:thoughtful-prediction}, top) as
\begin{equation}
  \lstandard = - \sum_{j=1}^{J} 
  \log \pT\big( \chunk{j} \mid \prefix{j} \big)
  \label{eq:standard loss},
\end{equation}
where the log-probability of a chunk is the sum of its per-token log-probabilities:
\[
    \log \pT\big(\chunk{j} \mid \prefix{j}\big) = 
    \sum_{t=K(j-1)+1}^{Kj} 
    \log \pT\big(x_t \mid x_{<t} \big)
    .
\]

\paragraph{Generative model.}
Thoughtful prediction adds a second role alongside the \predictor{}: a \thinker{} \(\qP\) that conditions on the preceding chunks $\prefix{j}$ to generate thoughts useful in predicting the next chunk $\chunk{j}$ (\cref{fig:thoughtful-prediction}, bottom).
We adapt the predictor \(\pT\) to condition on thoughts, making it thoughtful, by inserting the thought into its context along with the preceding chunks (prompt details in \S\ref{app:exp:cpt}).

We predict the first chunk \(\chunk{1}\) with standard prediction, and later chunks \(\chunk{j}\), \(2 \leq j \leq J\), as follows:
\begin{enumerate}
    \item Sample a thought \(z\) from the thinker, conditioned on the preceding chunks: \(z \sim \qP(z \mid \prefix{j})\).

    \item Predict the next chunk \(\chunk{j}\) with the \tpredictor{}, conditioned on the preceding chunks and the thought: \(\pT(\chunk{j} \mid \prefix{j}, z)\).
\end{enumerate}
This defines a generative model from which we may sample.
We may also compute the NLL of document \(x\) under this model as
\begin{equation}
  -\log p_{\theta, \phi}(x)
  = -\log \pT(\chunk{1}) - \sum_{j=2}^{J} \log \E_{z \sim \qP(z \mid \prefix{j})}\Big[\pT\big(\chunk{j} \mid \prefix{j}, z\big)\Big].
  \label{eq:marginal}
\end{equation}

The expectation inside the $\log$ is difficult to stably estimate, so we optimize its Jensen's upper bound:
\begin{equation}
  \lthink
  = -\log \pT(\chunk{1}) - \sum_{j=2}^{J} \E_{z \sim \qP(z \mid \prefix{j})}\Big[\log \pT\big(\chunk{j} \mid \prefix{j}, z\big)\Big]
  \;\geq\; -\log p_{\theta,\phi}(x).
  \label{eq:thoughtful loss}
\end{equation}
Altogether, the thoughtful NLL bound $\Lthink = \E_{x \sim \mathcal{D}} [\lthink]$ provides us with a simple likelihood-based objective for RL pretraining.
It provides an unconditional form of the JEPO post-training objective \citep{tang2025jepo} for pretraining documents, and formalizes the Quiet-STaR objective \citep{zelikman2024quietstar} as a document NLL bound.

\subsection{Training algorithm}
\label{sec:method:trainalgo}

We train the \tpredictor{} $\pT$ and \thinker{} $\qP$ by optimizing
\begin{equation}
  \min_{\theta, \phi} \Lthinktrain.
  \label{eq:train objective}
\end{equation}

For simplicity, we branch a base LM into two copies that separately play the roles of \tpredictor{} and \thinker{}, and begin with a \textbf{warmstart CPT} step that prepares the \predictor{} to condition on thoughts, using thoughts sampled from the initial \thinker{}.
This allows us to remove stabilization tricks previously employed by RL pretraining algorithms such as auxiliary heads \citep{zelikman2024quietstar} and EMA teachers \citep{hatamizadeh2025rlp} (see \S\ref{sec:related_work} for further discussion).

\begin{figure}[t]
  \centering
  \includegraphics[width=0.9\linewidth]{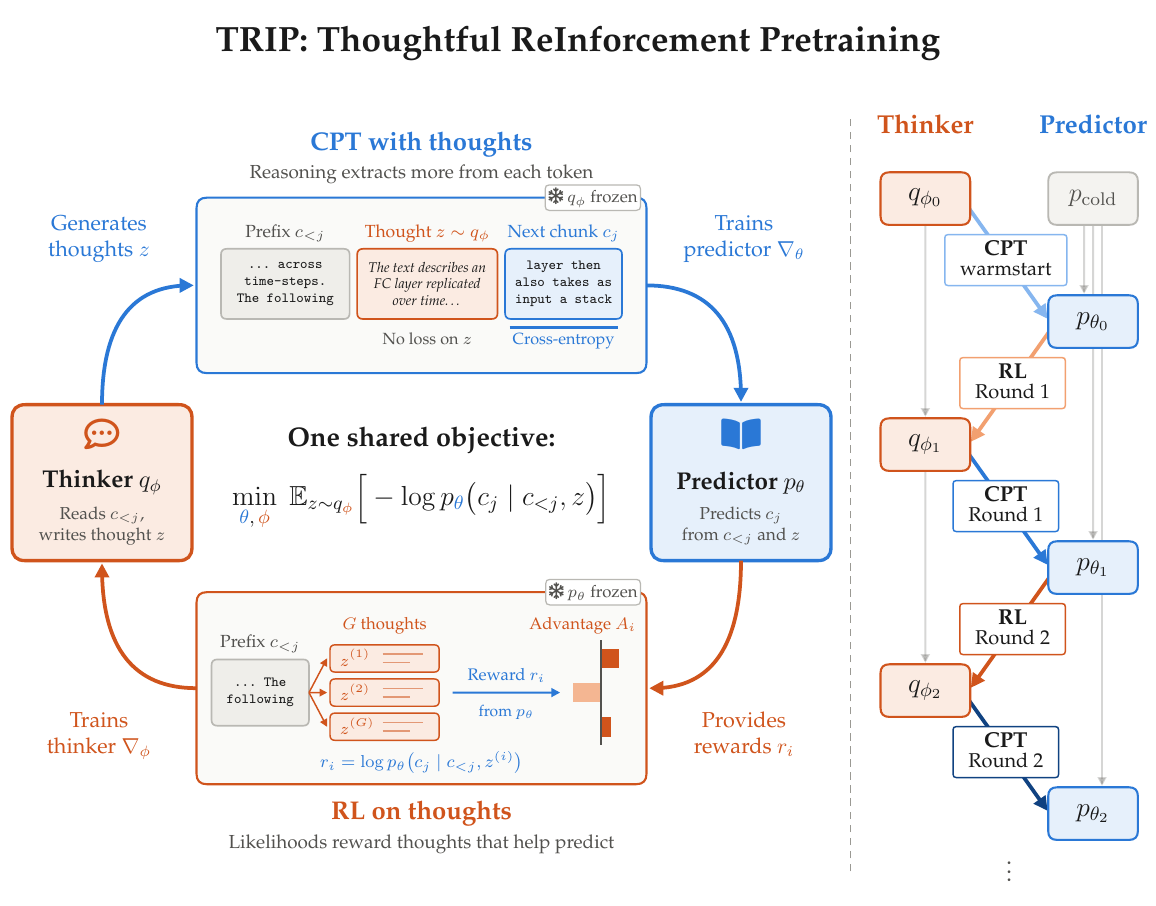}
  \caption{
  \textbf{\ourmethod{} trains the \thinker{} and \predictor{} via alternating minimization of a Jensen's upper bound on corpus negative log-likelihood.}
  \emph{Left:} In \cptthink{} (\S\ref{subsec:method:predictor}), we freeze the \thinker{} \(\qP\), sample a thought \(z\) for each prefix \(\prefix{j}\), and train the \tpredictor{} \(\pT\) with cross-entropy on the next chunk \(\chunk{j}\), taking no loss on \(z\).
  In \rlthink{} (\S\ref{subsec:method:thinker}), we freeze the \tpredictor{}, sample \(G\) thoughts per prefix, reward each thought \(z^{(i)}\) with \(r_i = \log \pT(\chunk{j} \mid \prefix{j}, z^{(i)})\), and update the \thinker{} with leave-one-out advantages \(A_i\).
  \emph{Right:} The alternating training procedure (\cref{alg:training}). We use \cptthink{} \warmstart{} to train \(p_{\theta_0}\) from \(p_{\mathrm{cold}}\).
  Each round then applies \rlthink{} to the \thinker{} followed by \cptthink{} of the \predictor{}.
  }
  \label{fig:training-algorithm}
\end{figure}

The training algorithm (\cref{fig:training-algorithm}) works by alternating minimization.
Before stating it in full, we describe the two alternating steps: optimizing the \predictor{} with CPT, and the \thinker{} with RL.

\subsubsection{Optimizing the \predictor{}}
\label{subsec:method:predictor}

In \textbf{\cptthink{}} (\cref{fig:training-algorithm}, top left), we sample thoughts from a frozen \thinker{} and use them in CPT of the \predictor{}.
The gradient of Eq.~\ref{eq:thoughtful loss} with respect to the \predictor{}'s parameters \(\gtheta\) is
\begin{equation}
  \nabla_{\gtheta} \lthink
  = -\nabla_{\gtheta} \log \pTg(\chunk{1}) - \sum_{j=2}^{J} \E_{z \sim \qP(z \mid \prefix{j})}\Big[\nabla_{\gtheta} \log \pTg\big(\chunk{j} \mid \prefix{j}, z\big)\Big].
  \label{eq:CPTWithThoughts}
\end{equation}
We estimate this gradient without bias by sampling one thought per chunk, inserting it into the \tpredictor{}'s context, and taking the usual gradient on the cross-entropy loss over the chunk's tokens. 
We take no cross-entropy loss on the thought tokens themselves, though the model learns to condition on the thought for better chunk prediction.

\subsubsection{Optimizing the \thinker{}}
\label{subsec:method:thinker}

Next, in \textbf{\rlthink{}} (\cref{fig:training-algorithm}, bottom left), we freeze the \tpredictor{} and use it as a reward function to optimize the \thinker{} with RL.
The \thinker{}'s gradient is
\begin{align}
    \nabla_{\gphi} \lthink 
    &= 
    - \nabla_{\gphi} \sum_{j=2}^J \E_{z \sim \qPg(z \mid \prefix{j})}\big[\log \pT\big(\chunk{j} \mid \prefix{j}, z\big) \big]
    \\ &\propto
    - \nabla_{\gphi}
    \E_{j \sim \mathrm{Uni}(\{2, \dots, J\})}\Bigl[ 
        \E_{z \sim \qPg(z \mid \prefix{j})}\big[\textcolor{green2}{\log p_\theta\big(\chunk{j} \mid \prefix{j}, z\big)} \big]
    \Bigr].
\end{align}

The \textcolor{green2}{green term} is a dense, verifier-free reward $\textcolor{green2}{r_\theta(z; \chunk{1}, \dots, \chunk{j}) :=  \log p_\theta\big(\chunk{j} \mid \prefix{j}, z\big)}$ that quantifies how useful the thought \(z\) is to the \predictor{} \(\pT\) in predicting the chunk \(\chunk{j}\).
As we freeze the \predictor{} $\pT$ in this step, we may take the gradient with respect to $\gphi$ using the standard log-derivative trick.\footnote{If \(\theta = \phi\), then the resulting gradient is the sum of the predictor and thinker gradients, as shown in \citet{tang2025jepo}.}

We optimize the \thinker{} with RLOO against this reward \citep{kool2019buy, ahmadian2024rloo}.
Specifically, for chunk $\chunk{j}$, we sample $G$ thoughts $z^{(1)}, \dots, z^{(G)} \sim \qP(z \mid \prefix{j})$ and use the \tpredictor{} to assign each thought $z^{(i)}$ a reward $r_i$, and compute the leave-one-out advantage $A_i$:
\begin{equation}
  r_i = \log \pT\big(\chunk{j} \mid \prefix{j}, z^{(i)}\big),
  \qquad
  A_i = r_i - \frac{1}{G-1}\sum_{i' \neq i} r_{i'}.
  \label{eq:reward}
\end{equation}
The chunk's contribution to the policy gradient is then estimated without bias as
\begin{equation}
  \nabla_{\gphi} \E_{z \sim \qPg(z \mid \prefix{j})}\big[r_\theta(z; \chunk{1}, \dots, \chunk{j})\big]
  \approx
  \frac{1}{G}\sum_{i=1}^{G} A_i \, \nabla_{\gphi} \log \qPg\big(z^{(i)} \mid \prefix{j}\big).
  \label{eq:rloo}
\end{equation}

We apply no reward standard deviation or length normalization, and we train fully on-policy.

\subsubsection{Alternating steps}
\label{sec:method:alternating}

Altogether, our training algorithm (\cref{alg:training}; \cref{fig:training-algorithm}, right) first warmstarts the \predictor{} using \cptthink{}, so that it can reward useful thoughts during RL. 
Each subsequent round starts with RL of the \thinker{} against the \tpredictor, rewarding thoughts that help the \predictor{} anticipate the next chunk.
Then, the round concludes with CPT of the \predictor{} on thoughts sampled from the new \thinker{}, adapting the reward function to the improved thought distribution.

\begin{algorithm}[t]
\small
\DontPrintSemicolon
\SetKwInput{KwGiven}{Given}
\SetKw{ReturnPair}{return}
\caption{\ourmethod{}}
\label{alg:training}
\KwGiven{Initial predictor $p_{\mathrm{cold}}$, initial thinker $q_{\phi_0}$, training corpus $\Dtrain$, and $R$ RL--CPT rounds.}
Reserve a fixed set of documents $\DRL \subset \Dtrain$ for RL.\;
\textcolor{blue1}{\textbf{\Cptthink{}, \warmstart{}}}\;
On $\Dtrain \setminus \DRL$, sample thoughts with thinker $q_{\phi_0}$ and CPT $p_{\mathrm{cold}}$ into $p_{\theta_0}$, predicting chunks given thoughts (Eq.~\ref{eq:CPTWithThoughts}).\;
\For{$r=1,\ldots,R$}{
    \textcolor{blue1}{\textbf{\Rlthink{}}}\;
    Update \thinker{} $q_{\phi_{r-1}}$ to $q_{\phi_r}$ on $\DRL$ with RLOO, using the log-probability that the frozen \tpredictor{} $p_{\theta_{r-1}}$ assigns to the next chunk as the reward (Eq.~\ref{eq:reward}).\;
    \textcolor{blue1}{\textbf{\Cptthink{}}}\;
    \lIf{$r=R$}{$\mathcal D_{\mathrm{CPT}} \gets \Dtrain$}
    \lElse{$\mathcal D_{\mathrm{CPT}} \gets \Dtrain \setminus \DRL$}
    On $\mathcal D_{\mathrm{CPT}}$, sample fresh thoughts from $q_{\phi_r}$ and CPT $p_{\mathrm{cold}}$ into $p_{\theta_r}$, predicting chunks given thoughts (Eq.~\ref{eq:CPTWithThoughts}).\;
}
\ReturnPair $p_{\theta_R}, q_{\phi_R}$\;
\end{algorithm}

In all but the final CPT step, we split out the RL set $\DRL \subset \Dtrain$, and CPT on $\Dtrain \setminus \DRL$.
This ensures that during RL, the \predictor{} is never used to provide a reward for documents on which it was continually pretrained.
For simplicity, each CPT step restarts from the initial, pre-warmstart \predictor{} $p_{\mathrm{cold}}$.

\section{Experimental Setup}
\label{sec:setup}

Having described a minimal algorithm for RL pretraining, we now discuss the setup in which we evaluate its performance and scalability: CPT in a data-constrained regime with a token-limited training corpus.
Our experiments ask two questions:
\begin{enumerate}
    \item Does \ourmethod{} achieve a lower validation NLL than standard prediction?

    \item If so, do the gains persist with a larger corpus, larger model, or on different domains?
\end{enumerate}

\paragraph{Data.}
Our main experiments\footnote{All datasets are available at \url{https://huggingface.co/JackHsieh}.} use a corpus from the stat.ML arXiv category, which contains dense and technical statistical machine learning papers.
We take the \LaTeX{} sources of the papers from RedPajama \citep{weber2024redpajama} and sample one 4,096-token window from each paper. 
We consider train corpora $\Dtrain$ with 40M, 80M, and 160M tokens.
At all data scales, we hold out 1M tokens for RL on $\DRL$ and evaluate on a fixed 20M-token validation set.
To test \ourmethod{} on a variety of high-quality text, we also consider a corpus of humanities journal articles filtered from peS2o \citep{peS2o,kandpal2025common}.
\S\ref{app:exp:data} describes corpus construction in full.

\paragraph{Models.}
Prior studies of synthetic data or reasoning for pretraining data efficiency use a strong, often frontier teacher model to generate synthetic data \citep{benallal2024cosmopedia, maini2024wrap, yang2024entigraph, ruan2025bolt, kim2026megadocs}.
In contrast with these works, we use a \tpredictor{} and \thinker{} of matched capability to mitigate the contribution of distillation to the gains of our method.
We initialize the \predictor{} and \thinker{} to the base and post-trained variants of the same pretrained model (e.g., Qwen3-4B-Base as the \predictor{} and Qwen3-4B as the \thinker{}) \citep{yang2025qwen3}. 
We prefer this to initializing both roles from the same parameters because in practice, the base model is a stronger next-token predictor and the post-trained model has a better initial thought distribution.
We also test our method at a larger scale by pairing Qwen3-8B-Base with Qwen3-8B.

\paragraph{Baseline: CPT without thoughts.}
We compare to standard CPT, that is, a \lpredictor{} trained with \cptstd{} on the same train corpus $\Dtrain$. 
CPT without thoughts initializes from the same pretrained base model and performs CPT on the train corpus with replay from the DCLM web corpus \citep{li2024dclm}.
We tune the learning rate, replay rate, and number of epochs until they are locally certified, meaning that the selected configuration is better than any distance-1 neighbor on the hyperparameter grid, following \citet{wen2026fantastic, kim2025infinitecompute} (\S\ref{app:exp:thoughtless}).

\paragraph{\ourmethod{}.} 
For the CPT phase of \ourmethod{}, we reuse the hyperparameters of \cptstd{} with no further tuning.
We think every 8 tokens, by splitting each 4,096-token document into 512 chunks of $K = 8$ tokens.
We train on replay documents without thoughts, exactly as in \cptstd{}.
For RL, we tune only the learning rate, and find that a KL penalty is not necessary (\S\ref{app:exp:rl}).

\paragraph{Evaluation loss.}
We report validation loss as mean per-token NLL. 
For \cptstd{}, this is the standard loss in Eq.~\ref{eq:standard loss}. For \ourmethod{}, we match evaluation to training and use thinking to report an unbiased estimate of the Jensen's upper bound in Eq.~\ref{eq:thoughtful loss}, with one sampled thought per chunk.
Averaging over more thoughts would tighten the bound \citep{burda2016iwae}.
For plots that track loss with respect to epochs or RL steps, we subsample the chunks over which we compute the validation loss for efficiency. 
We report the full validation loss in final results.
Further evaluation details are provided in \S\ref{app:exp:eval}.

\paragraph{Quantifying data efficiency with a \emph{\dem{}}.}
To measure the data efficiency of our method, we fit a power law to the validation loss of our standard CPT baseline trained and tuned at each corpus size. Given a method's validation loss, we use this law to estimate the equivalent number of unique tokens that standard CPT would require to achieve the same validation loss. A method that matches the validation loss of standard CPT on 80M unique tokens, while training only on 40M unique tokens, would achieve a \dem{} of \(2\times\). Details on the power law fit are provided in \S\ref{app:exp:data-efficiency-multiplier}.

\section{Results}
\label{sec:results}

To answer the two questions posed in \S\ref{sec:setup}, we first consider CPT on the stat.ML arXiv corpus and introduce subsequent steps of the alternating minimization (Algorithm~\ref{alg:training}), finding that validation loss consistently improves beyond that of \cptstd{} (\S\ref{sec:results:main}).
Then, we show that the gains persist with scaling in the number of unique tokens, model size, and on a corpus of humanities journal articles (\S\ref{sec:results:scaling}).
Our data scaling experiments provide quantitative justification for the warmstart CPT step, as we find that the stability and absolute loss improvement from \rlthink{} scale with the number of tokens used for warmstart.
For simplicity and to keep experiments computationally tractable, we conduct our case study, data and model scaling studies, and domain ablation using a single round (\(R=1\) in Algorithm~\ref{alg:training}).
We conclude with the natural extension of iterating \ourmethod{} for additional rounds, finding continued loss improvements (\S\ref{sec:results:round2}).

\subsection{Case study: \ourmethod{} improves validation loss over CPT without thoughts}
\label{sec:results:main}

\begin{figure}[t]
  \centering
  \includegraphics{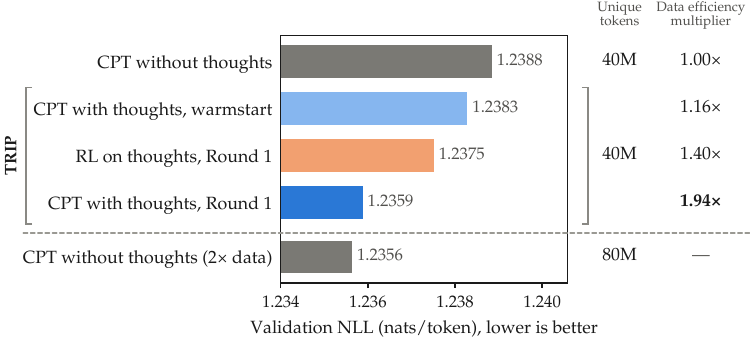}
  \caption{
  \textbf{One round of \ourmethod{} matches \cptstd{} on \(1.94\times\) more unique tokens.}
  We report validation NLL (lower is better) on \statml{} with Qwen3-4B.
  }
  \label{fig:casestudy-bars}
\end{figure}

\paragraph{Each step of alternation lowers validation NLL.}
\Cref{fig:casestudy-bars} reports validation NLL after each step of the training algorithm (Algorithm~\ref{alg:training}) using Qwen3-4B on the stat.ML arXiv corpus.
As the baseline, \cptstd{} on 40M unique tokens has a \dem{} of \(1\times\) by definition.
The first step of \ourmethod{}, warmstart \Cptthink{}, uses thoughts from the untrained \thinker{} $q_{\phi_0}$ to raise this to \(1.16\times\).
Next, performing \rlthink{}, generating thoughts from the resulting  \thinker{} $q_{\phi_1}$, and evaluating the warmstarted \predictor{} $p_{\theta_0}$ with them raises the \dem{} to \(1.40\times\).
Lastly, a final step of CPT on those thoughts over the full training set produces $p_{\theta_1}$ and reaches \(1.94\times\). 
We now inspect each step in more detail.

\begin{figure}[t]
  \centering
  \begin{subfigure}[t]{0.48\linewidth}
    \centering
    \includegraphics[width=\linewidth]{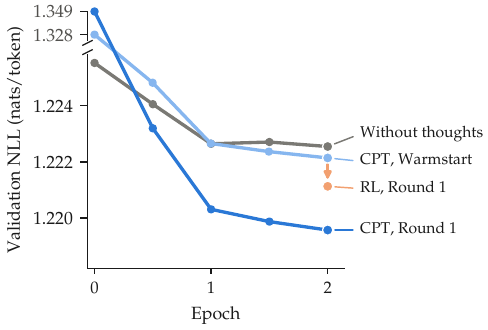}
    \caption{NLL versus CPT epochs}
    \label{fig:casestudy-dynamics:cpt-epochs}
  \end{subfigure}\hfill
  \begin{subfigure}[t]{0.48\linewidth}
    \centering
    \includegraphics[width=\linewidth]{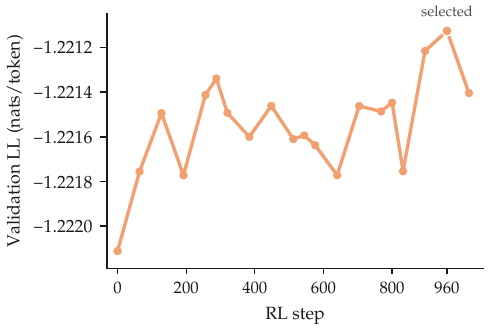}
    \caption{\rlthinkL{1}}
    \label{fig:casestudy-dynamics:rl-steps}
  \end{subfigure}
  \caption{
      \textbf{\Cptthink{} starts far behind \cptstd{} but overtakes it, and RL improves the thoughts throughout the run. }
      (\subref{fig:casestudy-dynamics:cpt-epochs}) Validation NLL (lower is better) over CPT epochs.
      The \textcolor{rlcolor}{arrow} marks the gain from performing \rlthinkR{1} using the warmstarted \predictor{} as a fixed reward, and then evaluating using the thoughts from the RL-trained \thinker{}.
      (\subref{fig:casestudy-dynamics:rl-steps}) Validation log-likelihood (higher is better) during \rlthinkR{1}, under the fixed warmstarted \predictor{}.
      \subsetnote{}
  }
  \label{fig:casestudy-dynamics}
\end{figure}

\paragraph{\Cptthink{} starts behind \cptstd{}, but quickly overtakes it.}
Before training, the initial \tpredictor{} $p_{\mathrm{cold}}$ has never seen thoughts in its context, so on step 0 its validation NLL is substantially worse than that of the base model (\cref{fig:casestudy-dynamics:cpt-epochs}).
However, in the warmstart \Cptthink{} phase, it catches up to the \lpredictor{} baseline after about 1 epoch.
This demonstrates that the \predictor{} must be explicitly trained to condition on thoughts.
In \cptthinkR{1}, the \tpredictor{} starts even further behind the \lpredictor{} baseline yet improves much faster than during warmstart CPT.

\paragraph{RL improves the thoughts throughout the run.}
During \rlthink{}, the \predictor{} is fixed, so any change in its validation NLL comes from the thoughts alone.
Validation log-likelihood is noisy between evaluations but continues to improve for 960 steps (\cref{fig:casestudy-dynamics:rl-steps}).
On the full validation set, the selected RL checkpoint increases the \dem{} from \(1.16\times\) to \(1.40\times\) (\cref{fig:casestudy-bars}). Qualitatively, we find that the thoughts become longer and more informative while remaining well-formed (\S\ref{app:thoughts:example-statml}).
Moreover, thoughts from the RL-trained \thinker{} $q_{\phi_1}$ enable substantial further gains in \cptthinkR{1}, which adapts to the improved thought distribution of $q_{\phi_1}$.

Altogether, this case study demonstrates that \ourmethod{} achieves a substantially lower validation NLL than standard prediction on the same 40M unique tokens, and that each step of \ourmethod{} contributes.

\subsection{Gains persist across data scale, model scale, and domains}
\label{sec:results:scaling}

We now turn to our second question and vary the number of unique tokens, model size, and text domain in turn, repeating the full pipeline and re-tuning the \cptstd{} baseline to local certification in each setting.

\begin{figure}[t]
  \centering
  \includegraphics{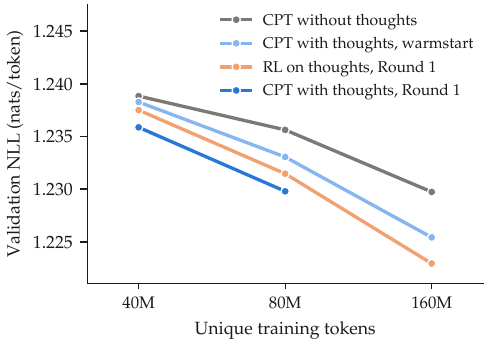}
  \caption{
  \textbf{\ourmethod{} consistently outperforms \cptstd{} as the unique token count scales.}
  Validation NLL (lower is better) on \statml{} at 40M, 80M, and 160M tokens with Qwen3-4B.
  }
  \label{fig:scaling-data-tokens}
\end{figure}

\paragraph{Gains hold as data scales.}
First, in \cref{fig:scaling-data-tokens}, we scale the size of the training corpus $\Dtrain$ beyond 40M unique tokens, repeating the algorithm on 80M and 160M unique tokens.

On the 80M-token training set, we see \ourmethod{}'s gains improve compared to the 40M-token training set. Warmstart \Cptthink{} alone achieves a \dem{} of \(1.44\times\), \rlthinkR{1} raises it to \(1.70\times\), and lastly, \cptthinkR{1} reaches \(\res{1.99}\times\).
At 160M tokens, \rlthinkR{1} achieves a \dem{} of \(1.59\times\).

\begin{figure}[t]
  \centering
  \includegraphics[width=0.55\linewidth]{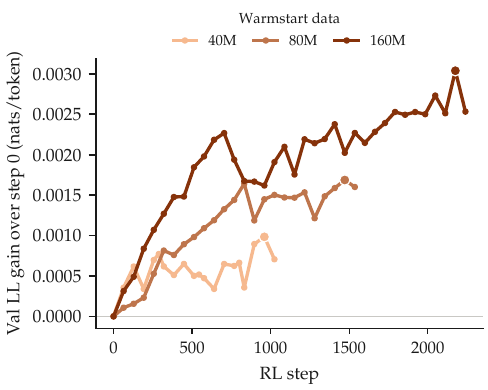}
  \caption{\textbf{\Rlthink{} \res{gains more} against a \predictor{} warmstarted on more data.}
  Gain in validation log-likelihood over step 0 (higher is better) during \rlthinkR{1} on \statml{} with Qwen3-4B, for each size of the warmstart corpus.
  Large markers show the selected RL checkpoints (\S\ref{app:exp:rl}).
  \subsetnote{}}
  \label{fig:rl-warmstart-data}
\end{figure}

We observe that gains scale in the number of unique tokens. To better understand this trend, we investigate how the data scale interacts with the stability of \rlthink{}. \Cref{fig:rl-warmstart-data} shows \rlthinkR{1} against \predictors{} warmstarted on 40M to 160M unique tokens. Warmstarting on larger corpora gives the \predictor{} more steps to learn how to use thoughts, which we hypothesize yields higher-quality rewards during RL.
This allows RL to remain more stable, continue improving for longer, and achieve larger absolute improvements in log-likelihood.

\begin{figure}[t]
  \centering
  \begin{subfigure}[b]{0.59\linewidth}
    \centering
    \includegraphics[width=\linewidth]{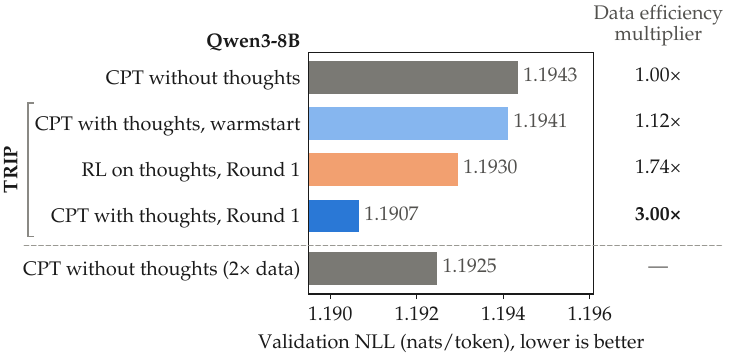}
    \caption{Final validation NLL}
    \label{fig:casestudy-bars-8b:bars}
  \end{subfigure}\hfill
  \begin{subfigure}[b]{0.38\linewidth}
    \centering
    \includegraphics[width=\linewidth]{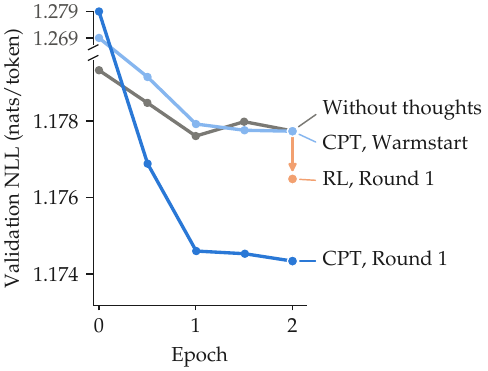}
    \caption{NLL versus CPT epochs}
    \label{fig:casestudy-bars-8b:cpt-epochs}
  \end{subfigure}
  \caption{
  \textbf{\ourmethod{} achieves a larger data efficiency multiplier as parameters scale from 4B to 8B.}
  Validation NLL (lower is better) on \statml{} at 40M tokens with Qwen3-8B-Base as the \predictor{} and Qwen3-8B as the \thinker{}.
  (\subref{fig:casestudy-bars-8b:bars}) After each step, in the format of \cref{fig:casestudy-bars}.
  (\subref{fig:casestudy-bars-8b:cpt-epochs}) Over CPT epochs, in the format of \cref{fig:casestudy-dynamics:cpt-epochs}; the RL curve is in \cref{fig:app:rl-lengths}.
  \subsetnote{}
  }
  \label{fig:casestudy-bars-8b}
\end{figure}

\paragraph{Gains hold for a larger model.}
In \cref{fig:casestudy-bars-8b}, we apply \ourmethod{} with Qwen3-8B-Base as \predictor{} and Qwen3-8B as \thinker{} on 40M tokens. 
Warmstart \cptthink{} achieves a \dem{} of \(1.12\times\) at 8B, compared to \(1.16\times\) at 4B.
\rlthinkR{1} raises it to \(1.74\times\), compared to \(1.40\times\) at 4B.
Lastly, \cptthinkR{1} reaches a \dem{} of \(3.00\times\), compared to \(1.94\times\) at 4B.
Moreover, analogous to the correlation we observe between data scale and the stability of \rlthink{}, the RL curve at 8B is more stable than the 4B curve (\S\ref{app:results:rl-curves}, \cref{fig:app:rl-lengths}).

\begin{figure}[t]
  \centering
  \begin{subfigure}[b]{0.59\linewidth}
    \centering
    \includegraphics[width=\linewidth]{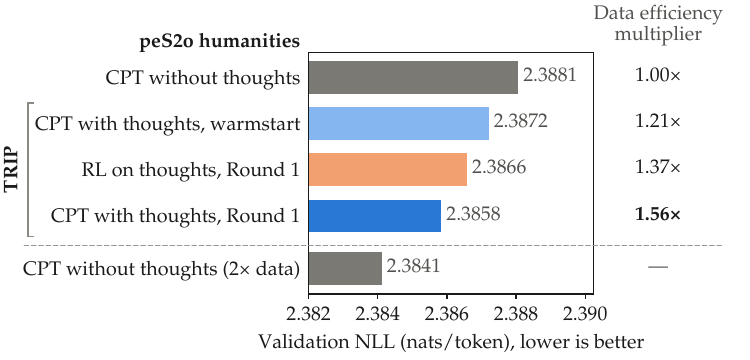}
    \caption{Final validation NLL}
    \label{fig:humanities-bars:bars}
  \end{subfigure}\hfill
  \begin{subfigure}[b]{0.38\linewidth}
    \centering
    \includegraphics[width=\linewidth]{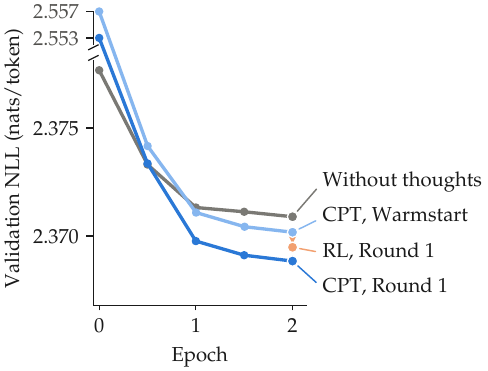}
    \caption{NLL versus CPT epochs}
    \label{fig:humanities-bars:cpt-epochs}
  \end{subfigure}
  \caption{
  \textbf{\ourmethod{} outperforms \cptstd{} on humanities journal articles,}
  matching \cptstd{} on \(1.56\times\) more unique tokens.
  Validation NLL (lower is better) on \humanities{} at 40M tokens with Qwen3-4B.
  (\subref{fig:humanities-bars:bars}) After each step, in the format of \cref{fig:casestudy-bars}.
  (\subref{fig:humanities-bars:cpt-epochs}) Over CPT epochs, in the format of \cref{fig:casestudy-dynamics:cpt-epochs}; the RL curve is in \cref{fig:app:rl-lengths}.
  \subsetnote{}
  }
  \label{fig:humanities-bars}
\end{figure}

\paragraph{Gains hold on humanities corpora.}
To evaluate \ourmethod{} in a domain where thoughts are harder to verify,
we curate a 40M-token corpus of journal articles in history, law, philosophy, art, and political science from peS2o \citep{peS2o,kandpal2025common} (\S\ref{app:exp:data:pes2o}).
At 4B parameters, the final \tpredictor{} achieves a \dem{} of \(1.56\times\) (\cref{fig:humanities-bars}).

Altogether, the gains of \ourmethod{} \res{hold} as the unique token count scales $4 \times$, as model parameters scale $2 \times$, and on humanities text.

\subsection{Further rounds of improvement}
\label{sec:results:round2}

\begin{figure}[t]
  \centering
  \begin{subfigure}[b]{0.59\linewidth}
    \centering
    \includegraphics[width=\linewidth]{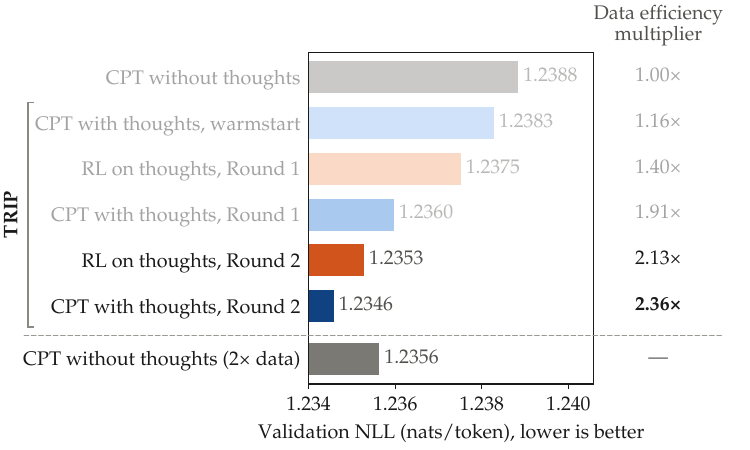}
    \caption{Final validation NLL}
    \label{fig:round2:bars}
  \end{subfigure}\hfill
  \begin{subfigure}[b]{0.38\linewidth}
    \centering
    \includegraphics[width=\linewidth]{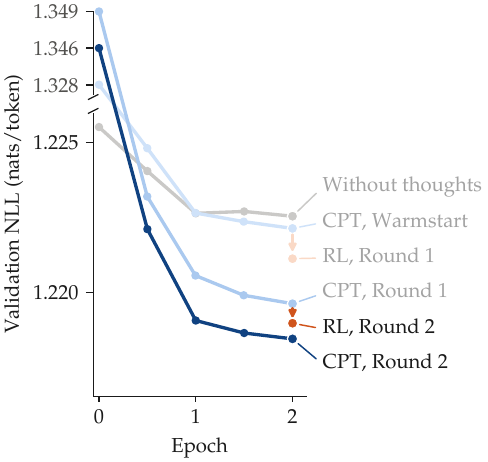}
    \caption{NLL versus CPT epochs}
    \label{fig:round2:cpt-epochs}
  \end{subfigure}
  \caption{
  \textbf{An additional round of RL and CPT \res{lowers validation NLL further}.}
  Validation NLL (lower is better) for the extended pipeline on 40M tokens of stat.ML arXiv at 4B parameters.
  (\subref{fig:round2:bars}) After each step, in the format of \cref{fig:casestudy-bars}. 
  (\subref{fig:round2:cpt-epochs}) Over CPT epochs, in the format of \cref{fig:casestudy-dynamics:cpt-epochs}, with the curves of \cref{fig:casestudy-dynamics:cpt-epochs} faded; the Round-2 RL curve is in \cref{fig:app:rl-lengths}.
  \subsetnote{}}
  \label{fig:round2}
\end{figure}

Our prior experiments use one RL--CPT round after the warmstart ($R=1$ in \cref{alg:training}).
To test whether another round improves loss further, in \cref{fig:round2}, we iterate $R=2$ rounds in the case study setting of 40M stat.ML arXiv tokens and Qwen3-4B (\cref{fig:casestudy-bars}).

The \cptthinkR{1} step now holds out the RL corpus $\DRL$, so that the \predictor{} $p_{\theta_1}$ can score thoughts on them during \rlthinkR{2}. 
\rlthinkR{2} initializes the \thinker{} from \(q_{\phi_1}\), the selected Round-1 RL checkpoint; we found that this works better than restarting the \thinker{} from \(q_{\phi_0}\).
\rlthinkR{2} again improves loss, raising the \dem{} from \(1.91\times\) to \(2.13\times\). 
Lastly, the final \cptthinkR{2} step uses all of $\Dtrain$ with thoughts from the \thinker{} $q_{\phi_2}$.

Altogether, we find that this second round raises the \dem{} from \(1.91\times\) after \cptthinkR{1} to \(2.36\times\) after \cptthinkR{2}.
\section{Discussion}
\label{sec:discussion}

\subsection{Conclusions}
We introduce a minimal RL pretraining algorithm, \ourmethod{}, based on the principle that RL may learn to reason through challenging next-token predictions in order to extract more from a text. The algorithm alternatingly trains a thinker producing thoughts given context, and a predictor conditioning on thoughts and context to predict future tokens, both optimized under a unified likelihood bound.

Empirically, \ourmethod{} improves pretraining data efficiency, that is, a model's ability to compress held-out documents under data constraints.
    We find that warmstarting the \predictor{} with a CPT phase is critical for its use as a stable text-prediction reward model (\S\ref{app:controls:untrained}). 
This enables an algorithm simplifying prior RL pretraining work \citep{zelikman2024quietstar,hatamizadeh2025rlp}, and we find that it scales favorably compared to a tuned CPT baseline along the axes of unique token count, model size, and algorithm steps.

\subsection{Limitations and future work}

\paragraph{Controlling test-time compute.}
Our algorithm is evaluated in the manner that it is trained, using thoughts.
Because the \thinker{} sees only the prefix, the result is still a valid likelihood bound of the text (Eq.~\ref{eq:thoughtful loss}), but does involve extra test-time compute compared to the standard predictor.
Future work could control the test-time compute while retaining the data efficiency gains of thinking, such as by distilling from the joint distribution of predictor and thinker as a bootstrapped teacher.

\paragraph{Deciding where to think.}
Because our goal is to establish a minimal RL pretraining algorithm that improves pretraining data efficiency, we adopt a simple heuristic for selecting the points at which a model thinks: every $K$ tokens.
However, we anticipate that certain tokens benefit disproportionately from thinking, such as those involving logical or commonsense reasoning. Future work could consider algorithms that prioritize thinking at such points to improve the compute efficiency of RL pretraining procedures.

\paragraph{Downstream transfer.}
Our study demonstrates that reasoning may be optimized in the service of compression during pretraining.
Another intriguing facet of RL pretraining is that it provides an abundance of environments for exploring and improving reasoning patterns.
We hope that future studies characterize how such patterns developed during RL pretraining transfer through post-training to downstream tasks, and that our minimal algorithm could be a testbed.

\section*{Acknowledgments}

We thank Luke Bailey, Kaiyue Wen, Michael Y. Li, and members of the Tatsu Lab, Tengyu Lab, and Stanford NLP Group for their helpful feedback.
JH acknowledges support from the Stanford CURIS program.
NB acknowledges support from an NSF Graduate Research Fellowship, Quad Fellowship, and Mercor Graduate Fellowship.
TM thanks the support of NSF 2522743.
TH was supported by a grant by HAI, gifts from Open Philanthropy, Amazon, Schmidt Sciences, the Tianqiao and Chrissy Chen Foundation and a grant under the NSF CAREER IIS-2338866, ONR N00014-24-1-2609, and DARPA Cooperative Agreement HR00112520013. This work does not necessarily reflect the position or policy of the government and no official endorsement should be inferred.
We gratefully acknowledge compute support from Nebius, the Stanford HAI--Google Cloud Credits Program, and the Google TPU Research Cloud (TRC).
This work also used Marlowe \citep{marlowe2025}, Stanford University's GPU-based Computational Instrument, supported by Stanford HAI and Stanford Research Computing.
Additionally, this work used the DeltaAI system at the National Center for Supercomputing Applications [award OAC 2320345] through allocation CIS261256 from the Advanced Cyberinfrastructure Coordination Ecosystem: Services \& Support (ACCESS) program \citep{boerner2023access}, which is supported by National Science Foundation grants \#2138259, \#2138286, \#2138307, \#2137603, and \#2138296.

\bibliographystyle{plainnat}
\bibliography{bibliography}

\clearpage
\appendix

\startcontents[appendix]
\section*{Appendix contents}

\printcontents[appendix]{}{1}{\setcounter{tocdepth}{2}}
\clearpage

\providecommand{\tok}[1]{\texttt{<|\detokenize{#1}|>}}
\providecommand{\edph}[1]{\textcolor{blue1}{\textit{#1}}}
\tcbset{edcode/.style={breakable,enhanced,colback=gray!8,colframe=gray!30,boxrule=0.5pt,
  arc=2pt,left=4pt,right=4pt,top=2pt,bottom=2pt}}

\section{Experiment details}
\label{app:exp}
In this section, we give further details on our training and evaluation setup.

\subsection{Data}
\label{app:exp:data}

\subsubsection{\statml{}}
\label{app:exp:data:statml}

Our main dataset is available at \url{https://huggingface.co/datasets/JackHsieh/statML-arxiv-iid-160M-20M}.

We start from the \texttt{.tex} files in the \texttt{arxiv} split of RedPajama-Data-1T,\footnote{\url{https://huggingface.co/datasets/togethercomputer/RedPajama-Data-1T}} which have already been stripped of their preambles, comments, and bibliographies.
We keep papers that are in the \texttt{stat.ML} arXiv category and are at least 4,096 tokens long under the Qwen3 tokenizer.
From these, we subsample 38,912 train papers and 4,864 validation papers. From each paper, we sample a single random 4,096-token window, which we treat as one document. We take only one window per paper to avoid correlations between documents.
These documents form our 160M-token train set and 20M-token validation set.

The train sets are nested: the 80M-token train set is a fixed random subset of 19,456 documents from the 160M-token train set, and the 40M-token train set is a fixed random subset of 9,728 documents from the 80M-token train set.
The validation set is fixed.

\subsubsection{\humanities{}}
\label{app:exp:data:pes2o}

This dataset is available at \url{https://huggingface.co/datasets/JackHsieh/peS2o-humanities-160M-20M-iid}.

\begin{figure}[H]
  \centering

    \includegraphics[width=0.48\linewidth]{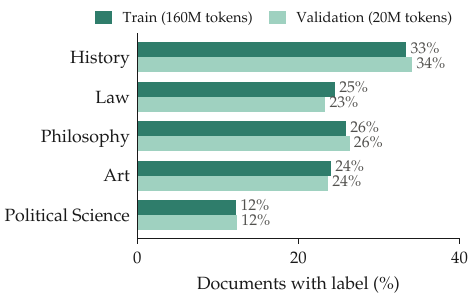}
  
  \caption{\textbf{History, law, philosophy, and art each label a quarter to a third of \humanities{} documents, in nearly equal shares across the splits.} Share of \humanities{} documents carrying each S2 field-of-study label, in the 160M-token training set and the 20M-token validation set. Papers can carry several labels, so the percentages sum to more than 100\%.}
  \label{fig:app:pes2o-subjects}
\end{figure}

We filter raw documents from \texttt{common-pile/peS2o}\footnote{\url{https://huggingface.co/datasets/common-pile/peS2o}}, a full-text, openly licensed subset of peS2o.
In addition to the text extracted from each PDF, this dataset exposes two sets of field-of-study labels for each paper as metadata, \texttt{s2fieldsofstudy} and \texttt{extfieldsofstudy}.
To filter out papers from the hard sciences, we keep a paper if
\begin{enumerate}[label=\roman*.]
    \item its S2 labels are a subset of \{History, Law, Philosophy, Art, Political Science\} and include at least one label other than Political Science, and
    \item its Ext labels are a subset of \{Art, Business, Economics, Geography, History, Philosophy, Political Science, Sociology\}.
\end{enumerate}
\Cref{fig:app:pes2o-subjects} shows the mix of subjects.

The remaining processing steps are identical to those for \statml{} (\S\ref{app:exp:data:statml}).
Although we collect 160M train tokens, we only use the 40M-token train subset for our main experiments, as well as the 80M-token train subset to fit the power law for the \dem{} (\S\ref{app:exp:data-efficiency-multiplier}).

\subsubsection{Replay}
\label{app:exp:data:replay}

Our replay data is available online.\footnote{\url{https://huggingface.co/datasets/JackHsieh/dclm-replay.seq-4096.tokens-32B}}

We take documents from DCLM-Baseline,\footnote{\url{https://huggingface.co/datasets/mlfoundations/dclm-baseline-1.0}} concatenate them with \tok{endoftext} separators, and chunk the resulting stream into sequences of 4,096 tokens.

\subsection{Models}
\label{app:exp:models}

For our main experiments, we use the Qwen3-4B family.
We initialize the \predictor{} from Qwen3-4B-Base and the \thinker{} from the post-trained Qwen3-4B.
For our model scaling experiments, we use Qwen3-8B-Base and Qwen3-8B in the same roles.

\subsection{Chunking and evaluation}
\label{app:exp:eval}

\paragraph{Chunks.}
We chunk each 4,096-token train and validation document into 512 chunks of 8 tokens each.
We designate all chunks except the first (511 of 512) as \emph{thoughtful} chunks: for each one we generate, and condition on, a thought that attempts to predict that chunk.
The first chunk is excluded, as there is no context from which to generate a useful thought.

\paragraph{Reported NLL.}
For every model, thoughtful or thoughtless, we sum the log-probabilities of the tokens in the 511 thoughtful chunks and the first chunk of each document and divide by $4{,}095$.
For \tpredictors{} this quantity is the Jensen upper bound of Eq.~\ref{eq:thoughtful loss} with one thought per chunk.

\paragraph{Subsampled evaluation during training.}
Whenever a plot tracks validation loss over the course of a run---that is, the \(x\)-axis is in epochs or RL steps---we evaluate on a fixed subset of one in every 32 thoughtful chunks to save compute.
Concretely, with chunks numbered $1, 2, \dots, 512$, we aggregate only over chunks $33, 65, 97, \dots, 481$.
We refer to this subset as \texttt{stride32}, and to the full set of chunks $1, 2, \dots, 512$ as \texttt{stride1}.
The \texttt{stride32} mean does not equal the \texttt{stride1} mean, but it tracks it closely.
All final reported losses in the body use \texttt{stride1}, i.e., the full validation set.

\subsection{Data efficiency multiplier estimate}
\label{app:exp:data-efficiency-multiplier}

\begin{figure}[H]
  \centering
  \includegraphics[width=\linewidth]{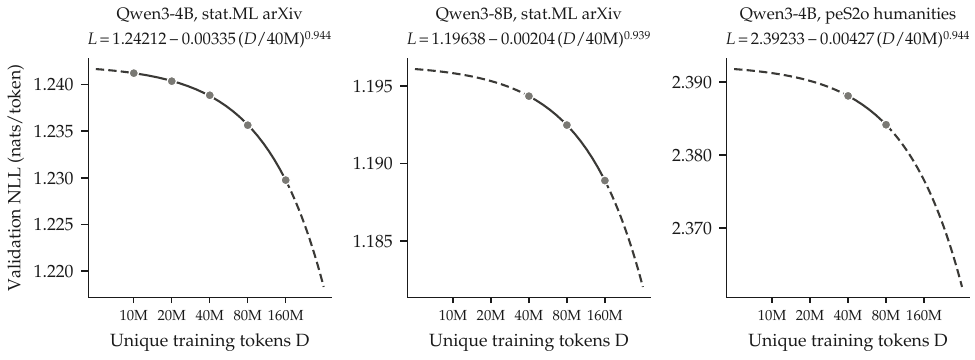}
  \caption{\textbf{Power-law fits to the validation NLL of \cptstd{} across corpus sizes.}
  Each panel fits \(L_{\textrm{standard}}(D)\) to the tuned \cptstd{} baseline (points) for one setting: Qwen3-4B on \statml{} (left), Qwen3-8B on \statml{} (middle), and Qwen3-4B on \humanities{} (right).
  Each fit is solid between the observed corpus sizes and dashed where it extrapolates.
  In every setting, the best fit is concave, with \(B < 0\) and \(\beta < 0\).}
  \label{fig:app:data-scaling-fits}
\end{figure}

To estimate the \dem{}, we fit a power law
\[
    L_{\textrm{standard}}(D) = L_0 + B \left( \frac{D}{40\textrm{M}} \right)^{-\beta},
\]
where \(D\) is the number of unique training tokens, to the validation NLL of \cptstd{}, tuned at each corpus size we train on.
We fit a separate law for each model and domain (\cref{fig:app:data-scaling-fits}), except for the \humanities{} domain, in which we borrow \(\beta\) from the \statml{} domain and fit the other two parameters.

\begin{figure}[H]
  \centering
  \includegraphics[width=0.5\linewidth]{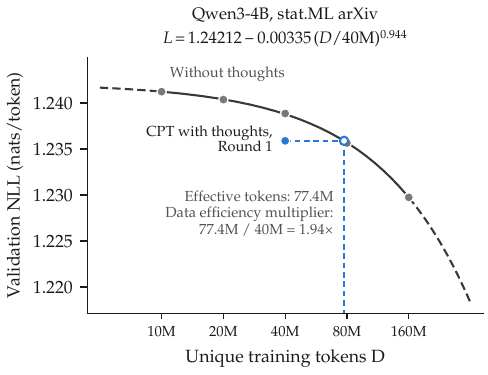}
  \caption{\textbf{Reading off the \dem{} from the fit.}
  With Qwen3-4B on 40M unique tokens of \statml{}, \cptthinkR{1} reaches a validation NLL that the \cptstd{} fit attains at 77.4M unique tokens, a \dem{} of \(77.4\textrm{M} / 40\textrm{M} = 1.94\times\).}
  \label{fig:app:dem-example}
\end{figure}

For a method that achieves validation NLL \(L\) on \(D\) unique tokens, we invert the fit to obtain the number of unique tokens \(D'\) that \cptstd{} would need to reach the same loss, and report the ratio
\[
    \textrm{\dem{}} = \frac{D'}{D},
    \qquad
    D' = 40\textrm{M} \cdot \left( \frac{L - L_0}{B} \right)^{-1/\beta}.
\]
\Cref{fig:app:dem-example} illustrates this procedure for \cptthinkR{1} with Qwen3-4B on 40M unique tokens of \statml{}, which matches \cptstd{} at 77.4M unique tokens, a \dem{} of \(1.94\times\).

We find that the best fits have \(B < 0\) and \(\beta < 0\), which is atypical. The concavity is unlikely to persist for sufficiently large \(D\).
We attribute this concavity to the data-constrained regime in which we train, akin to the small data region identified by \citet{hestness2017deeplearningscalingpredictable} before entering the more standard power-law region.

In most cases, we use the fit only to interpolate between observed \cptstd{} datapoints.
The only case in which we extrapolate is at 160M tokens, as it is the largest corpus size available. Here, our power law assumes the concavity continues and so offers a conservative estimate of the \dem{}.

\subsection{Thought generation}
\label{app:exp:pregen}

For each train and validation document and each $j \in \{2, 3, \dots, 512\}$, we generate a thought conditioned on the prefix \(\prefix{j}\) (the first \(8(j-1)\) tokens of the document), with the goal of predicting the chunk \(\chunk{j}\) (the next 8 tokens).
For \cptthink{} and for evaluation, the document text is known in advance, so we generate all thoughts ahead of time.

\paragraph{Prompt.}
Our \thinkers{} (Qwen3-4B and Qwen3-8B) are hybrid models; we sample from them in non-thinking mode to reduce computational cost.
We use the prompt in \cref{fig:app:prompt}, splicing in the prefix \(\prefix{j}\).

\begin{figure}[t]
\begin{tcolorbox}[edcode,unbreakable]
\begin{Verbatim}[breaklines,fontfamily=lmtt,fontsize=\footnotesize,commandchars=@\[\]]
<|im_start|>system
You are reading raw text that has been cut off mid-stream. Write a long, dense note that reasons about what comes IMMEDIATELY next — specifically the next 8 tokens, i.e. just the very next words right after the cut. The goal is reasoning that, combined with a model's raw token-level prediction from the text, helps a model or human predict what follows.
Focus tightly on the immediate continuation — the rest of the current word, symbol, clause, or sentence. Start by quoting the last few words before the cut exactly as they appear, and identify the exact state at the cut (mid-word, mid-clause, inside an equation, just after a heading or a colon, between list items, etc.). Then reason about what the very next few tokens must be there: what the local grammar, notation, or argument calls for, and which specific content or notation is most plausible right at that point. Use the earlier text — its notation, names, recurring patterns, and the direction of its argument — wherever it bears on the next words. Do NOT try to finish the paragraph, summarize the section, or describe where the broader text is heading — that is too far ahead. Stay at the scale of the next 8 tokens.
You do not need to write the continuation verbatim, but you may name the likely next words or notation when it sharpens the reasoning.
Write the note as plain prose: no labels, bullets, lists, headings, or other markup. Every sentence should carry information about the immediate continuation; no filler and no meta-commentary. Your note is read on its own, so put the reasoning itself in it, not a summary of it.
<|im_end|>
<|im_start|>user
The text so far:
<text>
@edph[(the text prefix inserted verbatim here)]
</text>

The text stops there. Write your note about the next 8 tokens.<|im_end|>
<|im_start|>assistant
<think>

</think>
The text
\end{Verbatim}
\end{tcolorbox}
\caption{\textbf{The prompt given to the \thinker{} to generate a thought.}
The prefix \(\prefix{j}\) replaces the placeholder in \edph{blue}.
The assistant turn is prefilled with an empty thinking block to trigger non-thinking mode, and with the words ``The text''.}
\label{fig:app:prompt}
\end{figure}

\paragraph{Prompt for \humanities{}.}
\label{app:exp:pregen:humanities-prompt}
For \humanities{}, the prompt is identical except for the last line of the user turn,
\begin{tcolorbox}[edcode]
\begin{Verbatim}[breaklines,fontfamily=lmtt,fontsize=\footnotesize]
The text stops there. Write your note about the next 8 tokens.
\end{Verbatim}
\end{tcolorbox}
which is replaced by a version with an explicit length guide:
\begin{tcolorbox}[edcode]
\begin{Verbatim}[breaklines,fontfamily=lmtt,fontsize=\footnotesize,commandchars=@\[\]]
That is where the cut falls. Write your note about the next 8 tokens. Do not write more than 2 paragraphs.
\end{Verbatim}
\end{tcolorbox}
We found this necessary to prevent run-ons when sampling from Qwen3-4B.
All other sampling settings are identical.

\paragraph{Sampling.}
We sample with \texttt{vllm}, stopping at \tok{im_end} or at a maximum output length of 1,024 tokens in most settings.
We use the officially recommended sampling hyperparameters for non-thinking mode: \texttt{temperature=0.7}, \texttt{top\_p=0.8}, \texttt{top\_k=20}, \texttt{min\_p=0}, and \texttt{repetition\_penalty=1.0}.

Generation within the RL loop uses different sampling settings (\S\ref{app:exp:rl}).
Once an RL checkpoint is selected, we return to the recommended hyperparameters above when sampling its thoughts for out-of-loop evaluation (i.e., \texttt{stride1} evaluation) and for \cptthink{}.

\paragraph{Post-processing.}
We post-process each generation by
\begin{enumerate}[label=\roman*.]
  \item stripping leading or trailing whitespace and \tok{im_end}, and
  \item wrapping the thought as
\begin{tcolorbox}[edcode]
\begin{Verbatim}[breaklines,fontfamily=lmtt,fontsize=\footnotesize,commandchars=@\[\]]
<|note|>
KEY:@edph[(the last 8 tokens of the prefix)]
THOUGHT:@edph[(the thought, including the prefilled "The text")]
<|/note|>
\end{Verbatim}
\end{tcolorbox}
\end{enumerate}
where \tok{note} and \tok{/note} are newly introduced tokens with ids \texttt{151669} and \texttt{151670}, respectively. The key is spliced in from the raw token ids of the preceding chunk \(\chunk{j-1}\), to help the predictor associate the thought with the text. We find that providing this key slightly improves the performance of CPT with thoughts, though our gains persist without it.
\S\ref{app:exp:cpt} describes how the embeddings of \tok{note} and \tok{/note} are initialized during \cptthink{}.

\paragraph{Examples.}
Examples of prefixes, the thoughts generated for them before and after RL, and the true next chunks are in \S\ref{app:thoughts:qualitative}.

\subsection{\Cptstd{}}
\label{app:exp:thoughtless}

We train with AdamW, with weight decay 0.01, \(\beta_1=0.9\), \(\beta_2=0.95\), and \(\epsilon = 10^{-8}\), and clip the gradient norm at 1.
We use a batch size of 32 and a cosine learning-rate schedule, with warmup over the first 5\% of training and decay to 0 by the end.
All CPT runs use FlashAttention-2 and FSDP2.
We tune the number of epochs, the learning rate, and the replay rate, as described below.
At each scale, across two seeds, which control the data order, the validation NLL of \cptstd{} varies by less than \(5 \times 10^{-5}\) nats per token.

\paragraph{Replay.}
Replay is additive: each epoch uses all main documents, plus enough replay documents that the fraction of replay documents in the epoch matches the specified replay rate as closely as possible.
The number of steps per epoch is therefore fixed at approximately
\[
  \frac{\text{\# train documents}}{\text{batch size} \cdot (1 - \text{replay rate})}.
\]
We sample new replay documents each epoch and never reuse them.

\paragraph{Finding locally certified hyperparameters.}
We initialize the \lpredictor{} from the base model and sweep the learning rate over \(\{7 \times 10^{-7}, 10^{-6}, 3 \times 10^{-6}, \dots, 3 \times 10^{-5}\}\), the replay rate over \(\{0.1, 0.25, 0.5, 0.75\}\), and the number of epochs over \(\{1, 2, 4\}\).
We sweep until a configuration is locally certified; that is, moving any one of the three to a neighboring grid value does not lower the final validation NLL.
\Cref{tab:app:cpt-hparams} lists the chosen values for each setting.

\begin{table}[H]
  \centering
  \caption{\textbf{\Cptstd{} hyperparameters.} Top: locally optimal values chosen for each setting. Bottom: values shared by all settings. \Cptthink{} reuses the values of the same setting. The 10M- and 20M-token settings are used only to fit the data scaling law (\S\ref{app:exp:data-efficiency-multiplier}).}
  \label{tab:app:cpt-hparams}
  \small
  \setlength{\tabcolsep}{4.5pt}
  \begin{tabular}{lccccccc}
    \toprule
    Corpus & \multicolumn{6}{c}{\statml{}} & \humanities{} \\
    \cmidrule(lr){2-7} \cmidrule(lr){8-8}
    Model (Qwen3) & 4B & 4B & 4B & 4B & 4B & 8B & 4B \\
    Train tokens & 10M & 20M & 40M & 80M & 160M & 40M & 40M \\
    \midrule
    Learning rate & $3 \times 10^{-6}$ & $3 \times 10^{-6}$ & $3 \times 10^{-6}$ & $7 \times 10^{-6}$ & $1 \times 10^{-5}$ & $3 \times 10^{-6}$ & $3 \times 10^{-6}$ \\
    Replay rate (DCLM) & 10\% & 10\% & 10\% & 25\% & 10\% & 25\% & 25\% \\
    Epochs & 2 & 2 & 2 & 2 & 2 & 2 & 2 \\
    \midrule
    Batch size & \multicolumn{7}{c}{32 sequences $\times$ 4,096 tokens} \\
    Optimizer & \multicolumn{7}{c}{AdamW, $(\beta_1, \beta_2) = (0.9, 0.95)$, $\epsilon = 10^{-8}$, weight decay 0.01} \\
    Schedule & \multicolumn{7}{c}{Cosine, 5\% warmup, decay to 0} \\
    Gradient clipping & \multicolumn{7}{c}{1.0} \\
    \bottomrule
  \end{tabular}
\end{table}

\subsection{\Cptthink{}}
\label{app:exp:cpt}

Rather than sweep again, we reuse the locally optimal hyperparameters found for \cptstd{} in the same setting (\cref{tab:app:cpt-hparams}). As a result, our CPT with thoughts may be slightly undertuned, although we find that these hyperparameters work well.

\paragraph{Placing the thought into context.}
For each thoughtful chunk \(\chunk{j}\), $j \in \{2, \dots, 512\}$, the post-processed thought is prepended to the prefix \(\prefix{j}\).
The cross-entropy loss is then evaluated on \(\chunk{j}\) conditioned on \texttt{[thought]}$\oplus$\(\prefix{j}\) as context.
\S\ref{app:controls:append} compares this with interjecting the thought between the prefix and the target.

\paragraph{Initializing the new tokens.}
Similar to \citet{hewitt2021initializing}, we initialize the embeddings of \tok{note} and \tok{/note} by drawing two different samples from a diagonal Gaussian whose mean and per-element standard deviation are computed from the existing vocabulary embedding matrix.
These embeddings are set only in the input embedding matrix.

\paragraph{Training/Validation step.}
When taking a training step or validating over a batch, for each document in the batch:
\begin{itemize}
  \item If the document is a source (non-replay) document:
  \begin{enumerate}
    \item The first chunk \(\chunk{1}\) is trained/evaluated in a standard autoregressive manner, without a thought.
    \item Every other chunk is trained/evaluated with its thought placed into context, as above.
  \end{enumerate}
  \item If the document is a replay document (only during training), we train on it with a single standard autoregressive pass, just as in \cptstd{}. 
\end{itemize}

We compute the standard cross-entropy loss on each chunk, conditioning on the preceding text and the thought. No loss is computed on the thought tokens during CPT.

When we re-encounter a chunk in a later epoch, we use a fresh thought rather than reusing an earlier one. These thoughts are sampled from the same prompt and prefix and thus differ only due to sampling variability.

\paragraph{Held-out documents for RL.}
We do not want to train the \thinker{} with RL against documents its \tpredictor{} has already seen and possibly overfit to.
Thus, in CPT runs that are followed by an RL phase, we hold out 256 documents (\(\approx\)1M tokens) for RL and train the first \tpredictor{} on the remaining documents. We hold the number of RL documents at 256 for every data size, though one could instead hold out a fixed proportion.
The final CPT step uses all training documents.
The validation set is unchanged.

\subsection{\Rlthink{}}
\label{app:exp:rl}
We use the trained \tpredictor{} as the rewarder to train the \thinker{} with RL.
We perform fully on-policy RL using \texttt{verl} \citep{sheng2024hybridflow}, initializing the \thinker{} from the post-trained model of the same size and family as the \predictor{} in the first round, and from the selected RL checkpoint of the previous round in any later round (\S\ref{sec:results:round2}).

\paragraph{Sampling.}
The sampling setup is the same as for thought generation (\S\ref{app:exp:pregen}), except for the following.
\begin{itemize}
  \item We use \texttt{temperature=1.0} and \texttt{top\_p=1.0} to encourage diversity during RL, though at the expense of widening the in-loop Jensen's gap.
  \item The maximum generation length is extended to 2,560 tokens, to encourage longer but coherent thoughts.
\end{itemize}

\paragraph{Reward.}
The thoughts are post-processed exactly as they are in \S\ref{app:exp:pregen}. The log-probabilities are then obtained from the trained \tpredictor{} in exactly the same way as in \S\ref{app:exp:cpt}.
The reward is the summed log-probability of the true next 8 tokens divided by 8, minus the length penalty described below.
Advantages are computed with RLOO; we apply neither standard-deviation normalization of rewards nor length normalization of the loss.

\paragraph{Length penalty.} We introduce a DAPO-style length penalty \citep{yu2025dapo} that scales from 0 at 2,048 tokens to $0.1$ at 2,560 tokens. This maximum penalty is about three times the within-group standard deviation of rewards and a tenth of the magnitude of the mean reward. Rollouts that exceed this length limit are clipped but included in the gradient with the maximum penalty of $0.1$.

\paragraph{Training.}
We use an RL batch size of 64 prompts per optimizer step, with 8 rollouts per prompt.
We train for at most 2 epochs, with a constant learning rate, no warmup, and no KL penalty. We sweep the learning rate over \(\{3\times 10^{-7}, 7\times 10^{-7}\}\).

\paragraph{Validation and checkpoint selection.}
We validate on the same 20M-token validation set with one rollout per prompt ($G = 1$), on the \texttt{stride32} subset (\S\ref{app:exp:eval}), and select the checkpoint with the highest \texttt{stride32} validation reward.

\section{Additional results}
\label{app:results}

In this section, we report the validation NLL of every stage in every setting (\S\ref{app:results:all-bars}), the validation log-likelihood and thought length over each \rlthink{} run (\S\ref{app:results:rl-curves}), and a control that replaces thoughts with repetitions of the context (\S\ref{app:results:keyrepeat}).

\subsection{Validation NLL for all settings}
\label{app:results:all-bars}

\begin{figure}[p]
  \centering
  \includegraphics[width=0.82\linewidth]{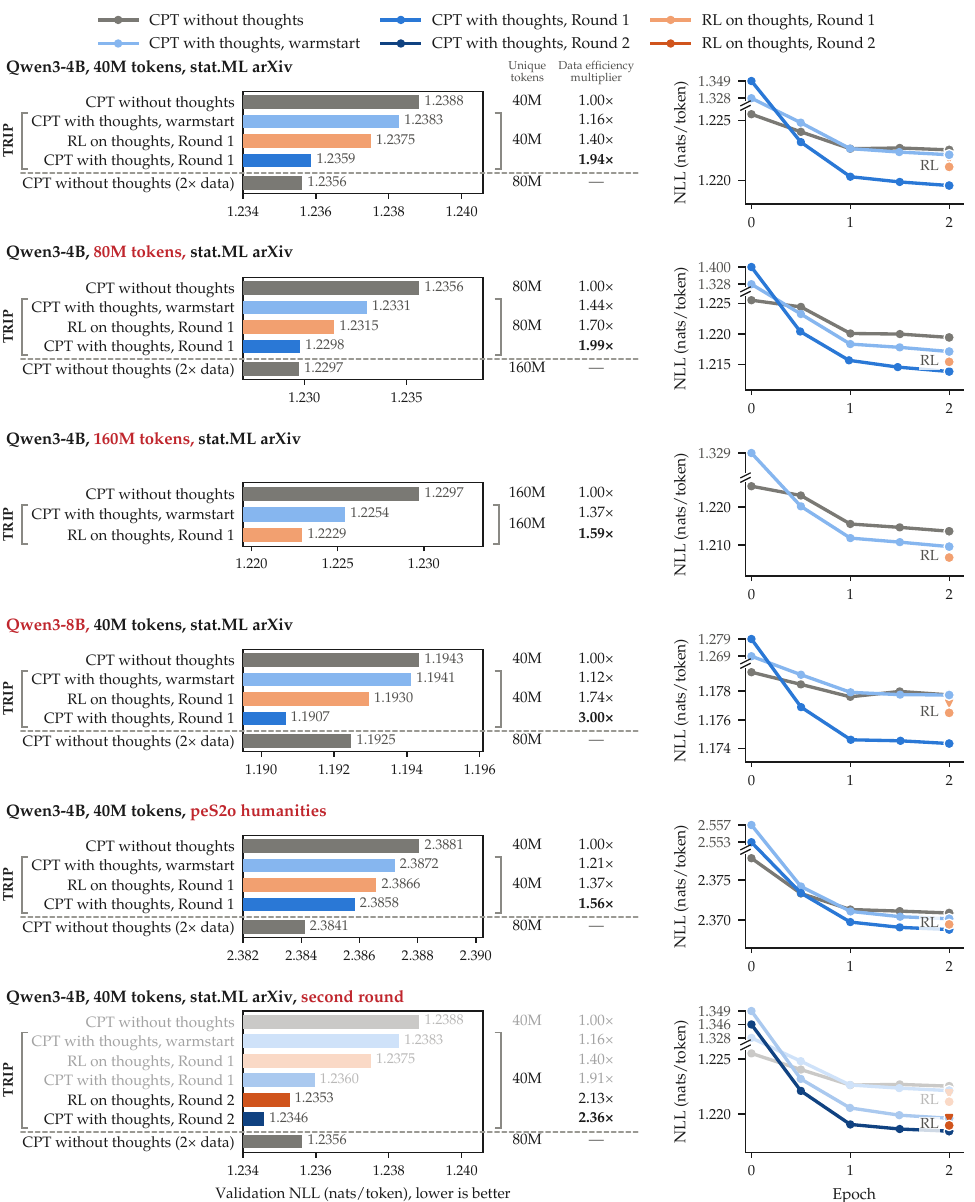}
  \caption{\textbf{In every setting, \ourmethod{} outperforms \cptstd{} on validation NLL while training on the same data.}
  Each row is one setting; the setting's difference from the case study (Qwen3-4B, 40M tokens, \statml{}) is in red.
  \textbf{Left}: validation NLL after each stage, with \cptstd{} on twice as many unique tokens below the dashed line for reference; the columns give the number of unique tokens and the \dem{} of each stage.
  \textbf{Right}: validation NLL over CPT epochs, with the result of \rlthinkL{1} (and Round 2, in the last row) marked at the final epoch.
  At 160M tokens, we did not run \cptthinkR{1} or \cptstd{} on twice the data.
  In the last row, \cptthinkR{1} holds out the 256 RL documents for \rlthinkR{2} (\S\ref{app:exp:cpt}), so its result differs slightly from the first row.
  Bars use the full validation set (\texttt{stride1}), and curves use the \texttt{stride32} subset (\S\ref{app:exp:eval}).}
  \label{fig:app:all-bars}
\end{figure}

\Cref{fig:app:all-bars} extends the bar charts of \S\ref{sec:results} to every setting in which we ran the full pipeline.
In each setting, every stage improves on \cptstd{} on the same data, and the final stage reaches a \dem{} between \(1.56\times\) and \(3.00\times\) (\S\ref{app:exp:data-efficiency-multiplier}).

\subsection{RL curves and thought length for all settings}
\label{app:results:rl-curves}

\begin{figure}[p]
  \centering
  \includegraphics[width=0.92\linewidth]{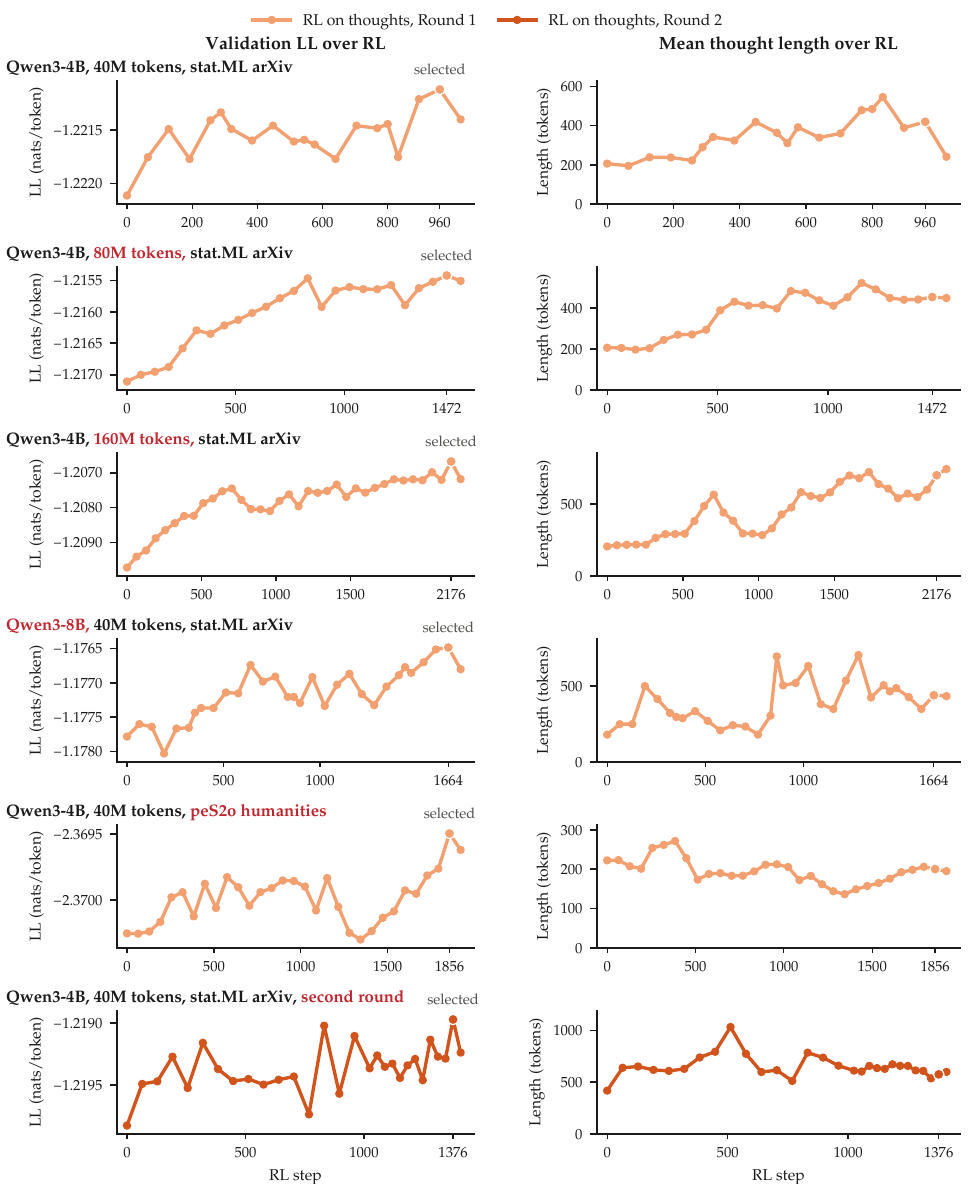}
  \caption{\textbf{RL against a warmstarted \predictor{} lengthens the thoughts in every \statml{} setting while improving validation log-likelihood.}
  Each row is one \rlthink{} run.
  \textbf{Left}: validation log-likelihood of the fixed \predictor{}, with the selected checkpoint marked (\S\ref{app:exp:rl}).
  \textbf{Right}: mean length, in tokens, of the thoughts sampled for the validation chunks at each evaluation.
  \subsetnote{}}
  \label{fig:app:rl-lengths}
\end{figure}

\Cref{fig:app:rl-lengths} shows the validation log-likelihood and the mean length of the sampled thoughts over each \rlthink{} run.
These are the RL curves for every setting in \cref{fig:app:all-bars}. In every \statml{} setting, the thoughts roughly double or triple in length during RL while staying coherent (\S\ref{sec:app:thoughts}), from about 200 tokens before RL to between about 400 and 750 tokens at the selected checkpoint.
On \humanities{}, by contrast, the thoughts stay at about 200 tokens throughout.
In the second round, RL starts from the longer thoughts of the Round-1 \thinker{} (about 400 tokens) and lengthens them further, to about 600 tokens.
Unlike in \S\ref{app:controls}, where the thoughts collapse, RL against a warmstarted \predictor{} improves the reward without shortening the thoughts.

\subsection{Filler ``thoughts''}
\label{app:results:keyrepeat}

\begin{figure}[tbp]
  \centering
  \begin{subfigure}[t]{0.72\linewidth}
    \vspace{0pt}
\begin{tcolorbox}[edcode]
\begin{Verbatim}[breaklines,fontfamily=lmtt,fontsize=\scriptsize]
<|note|> applications of the adjacency operator on the features applications of the adjacency operator on the features applications of the adjacency operator on the features... applications of the adjacency operator on the features<|/note|>
\end{Verbatim}
\end{tcolorbox}
    \caption{Repeated-context ``thought'' for the prefix of Example 1 in \S\ref{app:thoughts:example-statml}}
    \label{fig:app:keyrepeat:demo}
  \end{subfigure}\\[6pt]
  \begin{subfigure}[b]{0.57\linewidth}
    \centering
    \includegraphics[width=\linewidth]{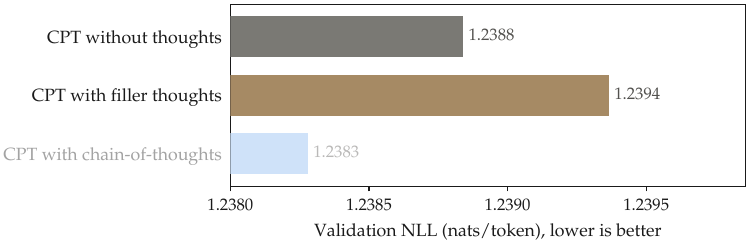}
    \caption{Final validation NLL}
    \label{fig:app:keyrepeat:bars}
  \end{subfigure}\hfill
  \begin{subfigure}[b]{0.36\linewidth}
    \centering
    \includegraphics[width=\linewidth]{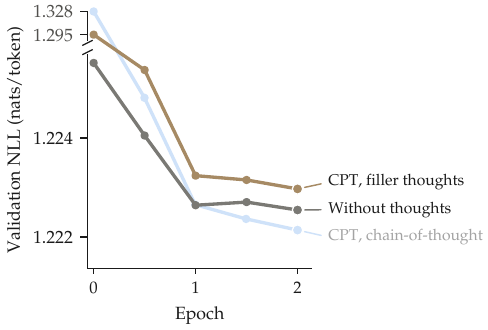}
    \caption{Validation NLL over CPT epochs}
    \label{fig:app:keyrepeat:epochs}
  \end{subfigure}
  \caption{\textbf{Repeating the context instead of thinking does worse than both \cptstd{} and real thoughts.}
  (\subref{fig:app:keyrepeat:demo}) The control replaces each thought with 32 repetitions of the 8 tokens before the target.
  (\subref{fig:app:keyrepeat:bars}) Validation NLL after two epochs at 40M tokens with Qwen3-4B; the faded bar is warmstart \cptthink{}, using chain-of-thoughts sampled from the initial \thinker{}.
  (\subref{fig:app:keyrepeat:epochs}) The same runs over CPT epochs, on the \texttt{stride32} subset (\S\ref{app:exp:eval}).}
  \label{fig:app:keyrepeat}
\end{figure}

A potential concern with \emph{prepending} thoughts (\S\ref{app:exp:cpt}) is that, by allowing another forward pass that focuses only on predicting a particular 8-token target, the model could tailor its representations of the prefix to only those 8 tokens at a time.
The content of the thoughts would then provide orientation more than information, with the real gains coming from the repeated forward pass.
To test this hypothesis, we compare against a thoughtful run (\statml{}, 40M train tokens, Qwen3-4B) in which each thought is replaced by 32 repetitions of the 8 tokens before the prediction target, signaling where the prediction target lies and allowing the model to orient itself accordingly (\cref{fig:app:keyrepeat:demo}).
At our scale, such filler ``thoughts'' do worse than both standard prediction and our model-sampled thoughts: CPT with them reaches a validation NLL of 1.2394 nats per token, compared with 1.2388 for \cptstd{} and 1.2383 for warmstart \cptthink{} (\cref{fig:app:keyrepeat}).
With enough training, we believe that these ``thoughts'' should have a slight advantage over standard autoregressive prediction.
However, this effect clearly does not explain all of our gains.

\section{Thoughts}
\label{sec:app:thoughts}

In this section, we show examples of thoughts before and after RL, across data scale, and across model size (\S\ref{app:thoughts:qualitative}), and the thoughts that help and hurt the \predictor{} most (\S\ref{app:thoughts:helpful}), and discuss whether the \thinker{} could leak memorized text (\S\ref{app:thoughts:contamination}).
How long thoughts are, and how their length changes during RL, is shown in \S\ref{app:results:rl-curves}.
All examples are from the validation sets of \statml{} and \humanities{}.

\subsection{Examples of thoughts}
\label{app:thoughts:qualitative}

Each example shows the end of a prefix, the true next 8 tokens, which the \thinker{} never sees, and the thought that each \thinker{} generates for that prefix.
Prefixes are shown from their last few hundred characters, with ``[...]'' marking where we cut the start; the \thinker{} sees the whole prefix.
All thoughts are sampled with the out-of-loop sampling hyperparameters of \S\ref{app:exp:pregen} and begin with the prefilled ``The text''.
The title of each box gives the length of the thought in tokens and its \emph{gain}: the NLL per token of the true chunk under the \thinker{}'s own \predictor{} without the thought, minus that with the thought, so that a positive gain means that the thought helps.
A \thinker{}'s own \predictor{} is the warmstarted \predictor{} of its setting, against which it was trained with RL; for Round-2 RL, it is the \cptthinkR{1} \predictor{} trained without the 256 RL documents.
Since each \thinker{} is scored by a different \predictor{}, gains are only roughly comparable across \thinkers{}.
Where a thought is too long to show in full, we mark approximately how many tokens we omit.
We typeset the math in the thoughts, and set in bold the phrases that the captions discuss.

\paragraph{How a thought is wrapped.}
\Cref{fig:app:thoughts:wrapped} shows the Round-1 RL thought of Example~1 (\cref{fig:app:thoughts:statml-1}) after post-processing (\S\ref{app:exp:pregen}), as it is placed in front of the chunk for the \predictor{}.

\begin{figure}[tbp]
  \centering
\begin{thoughtbox}[width=0.72\linewidth,center]{thinkerRLa}{Wrapped thought, as prepended to the chunk}
{\ttfamily \textless{}\textbar{}note\textbar{}\textgreater{}}\\
{\ttfamily KEY:} applications of the adjacency operator on the features\\
{\ttfamily THOUGHT:}The text cuts off mid-sentence in the process of explaining the practical limitations of using a high number of layers $K$ in graph neural networks like the GCN or SGC, which had previously been simplified by removing intermediate non-linearities. \thoughtomit{230} The continuation would likely elaborate on the specific challenges posed by deep propagation in this context, perhaps by discussing the interplay between the graph structure, the number of layers, and the effectiveness of feature learning, and how these factors influence the design choices in graph neural network architectures.\\
{\ttfamily \textless{}\textbar{}/note\textbar{}\textgreater{}}
\end{thoughtbox}
  \caption{\textbf{A thought as the \predictor{} sees it.} The thought is wrapped in the new \tok{note} and \tok{/note} tokens, after a key that repeats the last 8 tokens of the prefix.}
  \label{fig:app:thoughts:wrapped}
\end{figure}

\subsubsection{\statml{}}
\label{app:thoughts:example-statml}

For each example, we compare the \thinker{} before and after RL (\cref{fig:app:thoughts:statml-1,fig:app:thoughts:statml-2}), across the amount of data used for RL (\cref{fig:app:thoughts:statml-1-scale,fig:app:thoughts:statml-2-scale}), and across model sizes (\cref{fig:app:thoughts:statml-1-size,fig:app:thoughts:statml-2-size}).

\begin{figure}[tbp]
  \centering
\begin{doctextbox}[width=0.72\linewidth,center]{Prefix}
\begin{Verbatim}[breaklines,breaksymbolleft={},fontfamily=lmtt,fontsize=\scriptsize]
[...] features. Despite its simplicity, SGC performs on par with GCN on standard benchmarks (cf. Table \ref{tab:statistics}).

\paragraph*{Approximate personalized propagation of neural predictions (APPNP)} In theory, the number of layers $K$ of a GCN \eqref{eq:gcn} or a SGC \eqref{eq:sgc} can be arbitrary. However, high values of $K$ are rarely used in practice. The reason is that multiple applications of the adjacency operator on the features
\end{Verbatim}
\end{doctextbox}
\begin{tcbraster}[raster columns=3,raster equal height,raster column skip=4pt,raster row skip=4pt,raster before skip=4pt,raster after skip=4pt]
\begin{thoughtbox}[halign=flush left]{thinkerBase}{Qwen3-4B before RL\\\mbox{}\hfill 184 tokens, gain $+0.027$}
The text stops mid-sentence, specifically in the middle of the phrase ``the adjacency operator on the features.'' The next tokens would logically continue the explanation of why high values of $K$ are not commonly used in practice. Given the context, the author is discussing the practical limitations of using a large number of layers in graph neural networks. The immediate continuation would likely explain that repeated applications of the adjacency operator lead to \textbf{diminishing returns or increased computational cost}, which is a common consideration in machine learning model design. The next few tokens would probably introduce a reason related to either computational efficiency, overfitting, or the behavior of the graph's spectral properties. The most plausible continuation is: ``lead to \textbf{diminishing returns or increased computational cost}, as the influence of distant nodes becomes negligible after a certain number of layers.'' This follows the logical flow of the argument and aligns with the discussion of graph neural network design and practical considerations.
\end{thoughtbox}
\begin{thoughtbox}[halign=flush left]{thinkerRLa}{After Round-1 RL (step 960)\\\mbox{}\hfill 337 tokens, gain $+0.088$}
The text cuts off mid-sentence in the process of explaining the practical limitations of using a high number of layers $K$ in graph neural networks like the GCN or SGC, which had previously been simplified by removing intermediate non-linearities. The sentence under construction elaborates on why, despite the theoretical possibility of using arbitrarily many layers, in practice high values of $K$ are not commonly employed. The reason given is that multiple applications of the adjacency operator on the features lead to diminishing returns or other issues that make such extensive propagation less effective or feasible. The sentence continues to explain the nature of these issues---perhaps by describing the mathematical consequences of applying the adjacency operator repeatedly, such as \textbf{the loss of discriminative information}, the degradation of feature representations, or the increased computational cost without corresponding gains in performance. It may also connect this observation to the broader context of the paper's argument, which is that the effectiveness of graph neural networks depends on the data structure and the ratio $N_{obs}/D$, and that in regimes where this ratio is small---typical of many benchmark datasets---simple, linear models like SGC perform well because they avoid the complications of deep propagation. The sentence thus serves to justify why, even though deeper networks might be possible, they are not generally used, thereby reinforcing the paper's hypothesis that the appropriate complexity of a graph neural network depends on the specific characteristics of the dataset. The continuation would likely elaborate on the specific challenges posed by deep propagation in this context, perhaps by discussing the interplay between the graph structure, the number of layers, and the effectiveness of feature learning, and how these factors influence the design choices in graph neural network architectures.
\end{thoughtbox}
\begin{thoughtbox}[halign=flush left]{thinkerRLb}{After Round-2 RL (step 1,376)\\\mbox{}\hfill 475 tokens, gain $+0.442$}
The text cuts off mid-sentence explaining why high values of $K$ (the number of propagation layers) are not commonly used in practice for graph neural networks like GCN or SGC. The sentence continues to describe the issue with applying the adjacency operator multiple times on the features. Specifically, applying the adjacency matrix multiple times (i.e., raising it to a high power $K$) leads to a situation where the features become a linear combination of the original features weighted by the $K$-th power of the adjacency matrix. This process, while mathematically valid, has practical limitations. For example, as $K$ increases, the influence of distant nodes in the graph becomes more pronounced, which can lead to \textbf{over-smoothing}: the features of nodes become too similar to each other, losing the ability to distinguish between different nodes based on their local structure. This is a well-known problem in graph neural networks, where increasing the number of layers can cause the model to lose discriminative power. Additionally, the computational cost of computing $\tilde{\mathbf{A}}^K$ for large $K$ becomes prohibitive, as it \textbf{requires matrix exponentiation}, which is computationally expensive. \thoughtomit{200} This is part of the broader effort to understand how the design of graph neural networks, including the choice of $K$, affects their performance on node classification tasks, especially in the regime where $N_{obs}/D$ is small.
\end{thoughtbox}
\end{tcbraster}
\begin{doctextbox}[width=0.72\linewidth,center]{True next 8 tokens (never shown to the \thinker{}) \hfill NLL under \cptstd{}: 3.455}
\begin{Verbatim}[breaklines,breaksymbolleft={},fontfamily=lmtt,fontsize=\scriptsize]
 tend to produce an important smoothing effect on
\end{Verbatim}
\end{doctextbox}
  \caption{\textbf{Example 1, before and after RL: RL brings the \thinker{}'s explanation closer to the true continuation.} The text continues ``tend to produce an important smoothing effect on''. Before RL, the \thinker{} blames large \(K\) on ``diminishing returns or increased computational cost''. After Round-1 RL, it adds ``the loss of discriminative information'', and after Round-2 RL, it names over-smoothing, though it also wrongly claims that computing \(\tilde{\mathbf{A}}^K\) ``requires matrix exponentiation''.}
  \label{fig:app:thoughts:statml-1}
\end{figure}

\begin{figure}[tbp]
  \centering
\begin{doctextbox}[width=0.72\linewidth,center]{Prefix}
\begin{Verbatim}[breaklines,breaksymbolleft={},fontfamily=lmtt,fontsize=\scriptsize]
[...] features. Despite its simplicity, SGC performs on par with GCN on standard benchmarks (cf. Table \ref{tab:statistics}).

\paragraph*{Approximate personalized propagation of neural predictions (APPNP)} In theory, the number of layers $K$ of a GCN \eqref{eq:gcn} or a SGC \eqref{eq:sgc} can be arbitrary. However, high values of $K$ are rarely used in practice. The reason is that multiple applications of the adjacency operator on the features
\end{Verbatim}
\end{doctextbox}
\begin{tcbraster}[raster columns=2,raster equal height=rows,raster column skip=4pt,raster row skip=4pt,raster before skip=4pt,raster after skip=4pt]
\begin{thoughtbox}[halign=flush left]{thinkerBase}{Qwen3-4B before RL (abridged) \hfill 184 tokens, gain $+0.027$}
The text stops mid-sentence, specifically in the middle of the phrase ``the adjacency operator on the features.'' \thoughtomit{50} The immediate continuation would likely explain that repeated applications of the adjacency operator lead to \textbf{diminishing returns or increased computational cost}, which is a common consideration in machine learning model design. \thoughtomit{80}
\end{thoughtbox}
\begin{thoughtbox}[halign=flush left]{thinkerRLa}{After RL, 40M tokens (step 960) (abridged) \hfill 337 tokens, gain $+0.088$}
The text cuts off mid-sentence in the process of explaining the practical limitations of using a high number of layers $K$ in graph neural networks like the GCN or SGC, which had previously been simplified by removing intermediate non-linearities. \thoughtomit{70} The sentence continues to explain the nature of these issues---perhaps by describing the mathematical consequences of applying the adjacency operator repeatedly, such as \textbf{the loss of discriminative information}, the degradation of feature representations, or the increased computational cost without corresponding gains in performance. \thoughtomit{170}
\end{thoughtbox}
\begin{thoughtbox}[halign=flush left]{thinkerRLa}{After RL, 80M tokens (step 1,472) \hfill 436 tokens, gain $+0.142$}
The text stops mid-sentence with the phrase ``The reason is that multiple applications of the adjacency operator on the features.'' \thoughtomit{50} Given the context of graph neural networks and their training, the next words should address the specific challenges of repeated application, such as computational cost, vanishing or exploding gradients, or the loss of information due to repeated propagation.
\par\smallskip
The immediate continuation would likely elaborate on the computational inefficiency of high $ K $ values. \thoughtomit{60} This would involve mentioning the computational burden of applying the adjacency matrix multiple times, the potential for \textbf{feature degradation}, or the difficulty in optimizing with many layers.
\par\smallskip
The next 8 tokens would therefore most plausibly be:
\par\smallskip
``lead to high computational cost and \textbf{feature degradation}, making them impractical for large graphs.''
\par\smallskip
This continuation aligns with the previous discussion on the efficiency of SGC and the importance of the $ N_{obs}/D $ ratio. \thoughtomit{150}
\end{thoughtbox}
\begin{thoughtbox}[halign=flush left]{thinkerRLa}{After RL, 160M tokens (step 2,176) \hfill 803 tokens, gain $+0.481$}
The text cuts off mid-sentence, specifically within the explanation of why high values of $K$ are rarely used in practice for graph neural networks like GCN or SGC. \thoughtomit{60}
\par\smallskip
The sentence is explaining why increasing the number of propagation steps $K$ is not commonly used in practice. The adjacency operator, when applied repeatedly, has a significant impact on the features of the nodes. Specifically, in the context of graph signal processing, repeated application of the adjacency matrix (or its normalized version) corresponds to \textbf{a low-pass filtering operation} in the graph Fourier domain. This means that as $K$ increases, the influence of distant nodes on the features of a given node diminishes, and \textbf{the signal becomes increasingly smoothed out}. This is a key insight from spectral graph theory, where the adjacency matrix is treated as a linear operator that can be diagonalized in the graph Fourier basis. \thoughtomit{110}
\par\smallskip
The continuation would likely discuss the implications of this behavior for the performance of graph neural networks. \thoughtomit{100}
\par\smallskip
Furthermore, the text might introduce the concept of ``\textbf{graph smoothing}'' and how it affects the model's ability to capture fine-grained patterns in the data. \thoughtomit{210}
\par\smallskip
In summary, the immediate continuation of the text would elaborate on the consequences of repeatedly applying the adjacency matrix in graph neural networks, the role of graph spectral properties in determining the effectiveness of different $K$ values, and the implications of this behavior for model design and performance in semi-supervised learning tasks. \thoughtomit{40}
\end{thoughtbox}
\end{tcbraster}
\begin{doctextbox}[width=0.72\linewidth,center]{True next 8 tokens (never shown to the \thinker{}) \hfill NLL under \cptstd{}: 3.455}
\begin{Verbatim}[breaklines,breaksymbolleft={},fontfamily=lmtt,fontsize=\scriptsize]
 tend to produce an important smoothing effect on
\end{Verbatim}
\end{doctextbox}
  \caption{\textbf{Example 1, across data scale: \thinkers{} trained with RL on more data come closer to the true continuation.} All \thinkers{} are Qwen3-4B. The thoughts move from ``diminishing returns or increased computational cost'' before RL, to ``the loss of discriminative information'' after RL at 40M tokens and ``feature degradation'' at 80M, to ``a low-pass filtering operation'' under which ``the signal becomes increasingly smoothed out'' at 160M, a notion that the paper introduces earlier. Abridged thoughts are shown in full in \cref{fig:app:thoughts:statml-1}.}
  \label{fig:app:thoughts:statml-1-scale}
\end{figure}

\begin{figure}[tbp]
  \centering
\begin{doctextbox}[width=0.72\linewidth,center]{Prefix}
\begin{Verbatim}[breaklines,breaksymbolleft={},fontfamily=lmtt,fontsize=\scriptsize]
[...] features. Despite its simplicity, SGC performs on par with GCN on standard benchmarks (cf. Table \ref{tab:statistics}).

\paragraph*{Approximate personalized propagation of neural predictions (APPNP)} In theory, the number of layers $K$ of a GCN \eqref{eq:gcn} or a SGC \eqref{eq:sgc} can be arbitrary. However, high values of $K$ are rarely used in practice. The reason is that multiple applications of the adjacency operator on the features
\end{Verbatim}
\end{doctextbox}
\begin{tcbraster}[raster columns=3,raster equal height,raster column skip=4pt,raster row skip=4pt,raster before skip=4pt,raster after skip=4pt]
\begin{thoughtbox}[halign=flush left]{thinkerRLa}{Qwen3-4B after RL, 40M tokens (step 960) (abridged) \hfill 337 tokens, gain $+0.088$}
The text cuts off mid-sentence in the process of explaining the practical limitations of using a high number of layers $K$ in graph neural networks like the GCN or SGC, which had previously been simplified by removing intermediate non-linearities. \thoughtomit{70} The sentence continues to explain the nature of these issues---perhaps by describing the mathematical consequences of applying the adjacency operator repeatedly, such as \textbf{the loss of discriminative information}, the degradation of feature representations, or the increased computational cost without corresponding gains in performance. \thoughtomit{170}
\end{thoughtbox}
\begin{thoughtbox}[halign=flush left]{thinkerBase}{Qwen3-8B before RL\\\mbox{}\hfill 190 tokens, gain $+0.010$}
The text ends with ``the features'' and the next token is likely to be \textbf{a noun or a prepositional phrase}. Given the context, the sentence is discussing the application of the adjacency operator on features, which suggests the next word is ``matrix'' or ``vector''. The following words are likely to be ``matrix'' or ``vector'', followed by a description of the operation, such as ``in the graph'' or ``through the graph''. The next few tokens are expected to elaborate on the effect of applying the adjacency operator multiple times, possibly mentioning the graph structure or the transformation of features. The continuation is likely to be ``matrix'' or ``vector'', followed by a phrase that explains the operation's impact, such as ``in the graph'' or ``through the graph''. The next 8 tokens are expected to include ``matrix'', ``in'', ``the'', ``graph'', ``structure'', ``or'', ``through'', ``the''.
\end{thoughtbox}
\begin{thoughtbox}[halign=flush left]{thinkerRLa}{Qwen3-8B after RL (step 1,664)\\\mbox{}\hfill 393 tokens, gain $+0.180$}
The text introduces the practical limitation of using a large number of propagation steps $ K $ in both GCN and SGC models, setting the stage for a discussion of the trade-off between the number of layers and model performance. The very next step in the argument is likely to explain why high values of $ K $ are not commonly used, typically by pointing out that increasing $ K $ leads to \textbf{a phenomenon known as ``over-smoothing.''} This occurs because applying the adjacency matrix multiple times aggregates information from increasingly distant nodes, eventually causing the representations of all nodes to converge to a similar distribution and losing the ability to distinguish between different classes. Following this explanation, the discussion will probably introduce the APPNP model, which addresses this issue by introducing a mechanism to balance the influence of the initial node features and the propagated signals. Specifically, the next step is likely to present the APPNP formulation, which introduces a parameter $ \alpha $ that controls the proportion of the final output that comes from the initial features versus the propagated representations, with the model defined as $ h(\mathbf{X}) = (1 - \alpha) \mathbf{X} + \alpha \tilde{\mathbf{A}}^K \mathbf{X} \mathbf{W} $, or a more general formulation that allows for multiple layers of propagation with varying weights. This will be followed by a discussion of how APPNP mitigates over-smoothing by allowing a controlled blend of local and global information, potentially leading into a comparison of the expressiveness and effectiveness of APPNP relative to GCN and SGC, particularly in scenarios where the ratio $ N_{obs}/D $ is high. The argument may then proceed to discuss empirical results demonstrating that APPNP can achieve better performance than both GCN and SGC by optimizing this balance, possibly referencing the experimental results from the figure mentioned earlier, which varies the proportion of observed nodes and the number of random features.
\end{thoughtbox}
\end{tcbraster}
\begin{doctextbox}[width=0.72\linewidth,center]{True next 8 tokens (never shown to the \thinker{}) \hfill NLL under \cptstd{}: 3.455}
\begin{Verbatim}[breaklines,breaksymbolleft={},fontfamily=lmtt,fontsize=\scriptsize]
 tend to produce an important smoothing effect on
\end{Verbatim}
\end{doctextbox}
  \caption{\textbf{Example 1, across model size: after RL, Qwen3-8B names the smoothing effect.} All \thinkers{} are trained at 40M tokens. Before RL, Qwen3-8B only guesses the part of speech of the next word (``a noun or a prepositional phrase''); after RL, it names ``a phenomenon known as `over-smoothing'\,'', which the true text describes as ``an important smoothing effect''. Abridged thoughts are shown in full in \cref{fig:app:thoughts:statml-1}.}
  \label{fig:app:thoughts:statml-1-size}
\end{figure}

\begin{figure}[tbp]
  \centering
\begin{doctextbox}[width=0.72\linewidth,center]{Prefix}
\begin{Verbatim}[breaklines,breaksymbolleft={},fontfamily=lmtt,fontsize=\scriptsize]
[...] learning to create user clusters for privacy, which can then be utilized by advertisers at ad serving time. FLEDGE / PARAKEET / MACAW are proposals for running privacy-preserving auctions, where user signals are masked from advertising servers entirely while an auction mechanism determines which ads to show on a page.

In contrast, both Masked LARk and the Google's proposal \cite{google2020aggregatereporting} work on data \emph{after}
\end{Verbatim}
\end{doctextbox}
\begin{tcbraster}[raster columns=3,raster equal height,raster column skip=4pt,raster row skip=4pt,raster before skip=4pt,raster after skip=4pt]
\begin{thoughtbox}[halign=flush left]{thinkerBase}{Qwen3-4B before RL\\\mbox{}\hfill 267 tokens, gain $+0.155$}
The text stops there, mid-sentence, with the last few words being ``data after''. The next token is likely to be a verb or a noun that follows the phrase ``work on data after''. Given the context of the preceding discussion about privacy-preserving techniques in web advertising, the next words are likely to continue explaining the approach of Masked LARk in relation to data processing. The sentence is discussing how both Masked LARk and the Google's proposal work on data after a certain point, which suggests the next words might introduce \textbf{a specific point in the data processing pipeline} or a particular step in the methodology. The most plausible continuation would be a noun or a phrase that specifies the point in the data processing pipeline, such as ``collection'', ``processing'', ``analysis'', or ``transmission''. The next few tokens are likely to introduce a specific stage or aspect of the data handling process that follows the initial data collection or preprocessing step. The sentence is likely to elaborate on how the data is handled after a certain point in the workflow, which could involve data transformation, anonymization, or secure computation. The next words are expected to clarify the specific point in the data lifecycle where the privacy-preserving techniques are applied, thus continuing the explanation of how Masked LARk operates in the context of web advertising privacy.
\end{thoughtbox}
\begin{thoughtbox}[halign=flush left]{thinkerRLa}{After Round-1 RL (step 960)\\\mbox{}\hfill 456 tokens, gain $+0.021$}
The text cuts off mid-sentence in the process of explaining the distinction between the Masked LARk system and Google's earlier proposal, which also aims to address privacy concerns in web advertising by handling user data in a way that protects individual privacy while still allowing advertisers to gather useful metrics. The sentence under construction elaborates on the nature of the difference between the two approaches: while Google's proposal involves setting up a trusted third party---comprising a single entity or a small, carefully managed group---that aggregates and reports user data to ad servers, Masked LARk takes a different approach by using secure multi-party computation (MPC) to distribute the processing of user data across multiple semi-trusted helpers. \thoughtomit{260} The next words would elaborate on the specific technical differences between the two systems, perhaps by describing the cryptographic protocols used in Masked LARk, the roles of the helpers in the MPC framework, or the ways in which the system ensures that the ad server cannot infer individual user data from the aggregated results.
\end{thoughtbox}
\begin{thoughtbox}[halign=flush left]{thinkerRLb}{After Round-2 RL (step 1,376)\\\mbox{}\hfill 536 tokens, gain $+0.393$}
The text cuts off mid-sentence explaining the difference between the proposed Masked LARk system and Google's earlier proposal \textbackslash{}cite\{google2020aggregatereporting\}, which also uses secure multi-party computation (MPC) to build a privacy-preserving system for web advertising. Both systems aim to allow advertisers to collect and analyze user conversion data without exposing raw user data to ad servers, but they differ in the timing and nature of the data processing. Google's proposal processes data \textbf{after the user has interacted with a website (i.e., after a conversion event)}, where the user's data is split into secret shares and sent to MPC helpers who perform aggregation and reporting. Masked LARk, on the other hand, is described as working on data \textbackslash{}emph\{after\} some event, but the text cuts off before specifying what that event is. \thoughtomit{340} The text is building up to explaining the architecture and methodology of Masked LARk, contrasting it with existing approaches to highlight its innovations and benefits.
\end{thoughtbox}
\end{tcbraster}
\begin{doctextbox}[width=0.72\linewidth,center]{True next 8 tokens (never shown to the \thinker{}) \hfill NLL under \cptstd{}: 3.792}
\begin{Verbatim}[breaklines,breaksymbolleft={},fontfamily=lmtt,fontsize=\scriptsize]
 the impression, click or view has occurred
\end{Verbatim}
\end{doctextbox}
  \caption{\textbf{Example 2, before and after RL: only after Round-2 RL does the \thinker{} name the event that the data comes after.} The text continues ``the impression, click or view has occurred''. Before RL, the \thinker{} expects only ``a specific point in the data processing pipeline'', and after Round-1 RL, it discusses the differences between the two systems without naming the event. After Round-2 RL, it says that the data is processed ``after the user has interacted with a website (i.e., after a conversion event)''.}
  \label{fig:app:thoughts:statml-2}
\end{figure}

\begin{figure}[tbp]
  \centering
\begin{doctextbox}[width=0.72\linewidth,center]{Prefix}
\begin{Verbatim}[breaklines,breaksymbolleft={},fontfamily=lmtt,fontsize=\scriptsize]
[...] learning to create user clusters for privacy, which can then be utilized by advertisers at ad serving time. FLEDGE / PARAKEET / MACAW are proposals for running privacy-preserving auctions, where user signals are masked from advertising servers entirely while an auction mechanism determines which ads to show on a page.

In contrast, both Masked LARk and the Google's proposal \cite{google2020aggregatereporting} work on data \emph{after}
\end{Verbatim}
\end{doctextbox}
\begin{tcbraster}[raster columns=2,raster equal height=rows,raster column skip=4pt,raster row skip=4pt,raster before skip=4pt,raster after skip=4pt]
\begin{thoughtbox}[halign=flush left]{thinkerBase}{Qwen3-4B before RL (abridged) \hfill 267 tokens, gain $+0.155$}
The text stops there, mid-sentence, with the last few words being ``data after''. \thoughtomit{110} The most plausible continuation would be a noun or a phrase that specifies \textbf{the point in the data processing pipeline}, such as ``collection'', ``processing'', ``analysis'', or ``transmission''. \thoughtomit{110}
\end{thoughtbox}
\begin{thoughtbox}[halign=flush left]{thinkerRLa}{After RL, 40M tokens (step 960) (abridged) \hfill 456 tokens, gain $+0.021$}
The text cuts off mid-sentence in the process of explaining the distinction between the Masked LARk system and Google's earlier proposal, which also aims to address privacy concerns in web advertising by handling user data in a way that protects individual privacy while still allowing advertisers to gather useful metrics. \thoughtomit{400}
\end{thoughtbox}
\begin{thoughtbox}[halign=flush left]{thinkerRLa}{After RL, 80M tokens (step 1,472) \hfill 455 tokens, gain $+0.228$}
The text stops mid-sentence with the phrase ``data after'' in the context of contrasting Masked LARk and Google's proposal. \thoughtomit{30} The key point here is that Google's proposal works on data \textbf{``after'' some processing}, likely referring to data that has already been aggregated or transformed. \thoughtomit{60}
\par\smallskip
The next 8 tokens will logically continue this comparison, explaining how Masked LARk operates on data after it has been securely shared and processed, and how this differs from Google's method. \thoughtomit{80}
\par\smallskip
The next 8 tokens are likely to be:
\par\smallskip
``the data is shared and processed in a privacy-preserving manner, allowing for more flexible and accurate aggregation while maintaining user anonymity.''
\par\smallskip
This continuation makes sense because it directly follows the contrast between the two approaches, explaining that Masked LARk operates on data that has been securely shared and processed, and that this allows for more accurate and flexible aggregation without compromising user privacy. \thoughtomit{110}
\end{thoughtbox}
\begin{thoughtbox}[halign=flush left]{thinkerRLa}{After RL, 160M tokens (step 2,176) \hfill 789 tokens, gain $+0.598$}
The text cuts off mid-sentence, specifically after the phrase ``data after'' in the sentence: ``In contrast, both Masked LARk and the Google's proposal \textbackslash{}cite\{google2020aggregatereporting\} work on data \textbackslash{}emph\{after\}''. \thoughtomit{40} The sentence is in the process of explaining the key difference between these two approaches, particularly in terms of when and how the data is processed \textbf{relative to the conversion events or user behavior} that the system aims to measure.
\par\smallskip
The immediate continuation of the sentence would logically elaborate on the distinction between the two approaches. \thoughtomit{40} Specifically, the author is likely explaining that both systems process data that occurs after the user has interacted with the website or completed a conversion event, such as clicking on an ad or making a purchase. \thoughtomit{80}
\par\smallskip
For example, the text might continue by stating that both Masked LARk and Google's proposal operate on data that is collected after the user has taken action (e.g., after a conversion), \textbf{but before the ad is served or the bid is determined}. \thoughtomit{30}
\par\smallskip
Following this, the text might describe how the data is processed in these systems. \thoughtomit{110}
\par\smallskip
Additionally, the text may contrast this approach with others, such as FLoC, which uses federated learning to create user clusters based on behavior, or FLEDGE, which focuses on privacy-preserving auctions where user signals are entirely masked. \thoughtomit{40}
\par\smallskip
The next 8 tokens would thus likely read something like: ``the user has completed a conversion event, such as clicking on an ad or making a purchase, and before the ad is served or the bid is determined. \thoughtomit{70}
\par\smallskip
This continuation would clarify the operational timeline of the systems, their data processing methods, and how they differ from other privacy-preserving approaches in the field of web advertising. \thoughtomit{40}
\end{thoughtbox}
\end{tcbraster}
\begin{doctextbox}[width=0.72\linewidth,center]{True next 8 tokens (never shown to the \thinker{}) \hfill NLL under \cptstd{}: 3.792}
\begin{Verbatim}[breaklines,breaksymbolleft={},fontfamily=lmtt,fontsize=\scriptsize]
 the impression, click or view has occurred
\end{Verbatim}
\end{doctextbox}
  \caption{\textbf{Example 2, across data scale: only the \thinker{} trained with RL on 160M tokens relates the data to the user's actions.} All \thinkers{} are Qwen3-4B. Before RL and after RL at 40M tokens, the \thinker{} never names the event that the data comes after, and at 80M, it says only ``after some processing''. At 160M, it places the processing ``relative to the conversion events or user behavior'', though it also wrongly adds ``before the ad is served or the bid is determined''. Abridged thoughts are shown in full in \cref{fig:app:thoughts:statml-2}.}
  \label{fig:app:thoughts:statml-2-scale}
\end{figure}

\begin{figure}[tbp]
  \centering
\begin{doctextbox}[width=0.72\linewidth,center]{Prefix}
\begin{Verbatim}[breaklines,breaksymbolleft={},fontfamily=lmtt,fontsize=\scriptsize]
[...] learning to create user clusters for privacy, which can then be utilized by advertisers at ad serving time. FLEDGE / PARAKEET / MACAW are proposals for running privacy-preserving auctions, where user signals are masked from advertising servers entirely while an auction mechanism determines which ads to show on a page.

In contrast, both Masked LARk and the Google's proposal \cite{google2020aggregatereporting} work on data \emph{after}
\end{Verbatim}
\end{doctextbox}
\begin{tcbraster}[raster columns=3,raster equal height,raster column skip=4pt,raster row skip=4pt,raster before skip=4pt,raster after skip=4pt]
\begin{thoughtbox}[halign=flush left]{thinkerRLa}{Qwen3-4B after RL, 40M tokens (step 960) (abridged) \hfill 456 tokens, gain $+0.021$}
The text cuts off mid-sentence in the process of explaining the distinction between the Masked LARk system and Google's earlier proposal, which also aims to address privacy concerns in web advertising by handling user data in a way that protects individual privacy while still allowing advertisers to gather useful metrics. \thoughtomit{400}
\end{thoughtbox}
\begin{thoughtbox}[halign=flush left]{thinkerBase}{Qwen3-8B before RL\\\mbox{}\hfill 126 tokens, gain $+0.083$}
The text stops at ``data \textbackslash{}emph\{after\}''. The sentence is mid-clause, with the word ``after'' following the phrase ``data \textbackslash{}emph\{after\}''. The next token is likely a preposition or a noun that completes the phrase, such as ``processing'' or ``collection'', which would logically follow ``data after'' in the context of discussing when data is handled in the system. Given the surrounding discussion about data flow and processing steps in the system, \textbf{the next token is most plausibly ``processing''}, setting up a continuation about when or how data is processed in the context of the proposed system.
\end{thoughtbox}
\begin{thoughtbox}[halign=flush left]{thinkerRLa}{Qwen3-8B after RL (step 1,664)\\\mbox{}\hfill 353 tokens, gain $+0.153$}
The text introduces a contrast between Masked LARk and Google's proposal by noting that both operate on data ``after'' a certain point in the advertising workflow, which sets the stage for a discussion of the stage at which privacy-preserving computations are applied. The next logical step is to specify this point, likely referring to the stage where \textbf{conversion data is processed after user interaction with ads}. This would be followed by a comparison of the two approaches: Google's proposal, which relies on a trusted third party with secure aggregation protocols, and Masked LARk, which introduces a framework that extends beyond simple aggregation to support more complex operations like machine learning model training. The discussion would then likely introduce the concept of ``conversion signals'' or ``user interaction data'' as the input to these systems, leading into a discussion of how each approach handles the confidentiality and utility of this data. Specifically, the text would probably introduce the idea that both systems aim to prevent advertisers from directly accessing individual user data, but differ in how they enable the computation of aggregate metrics or the training of predictive models. This would be followed by a discussion of the technical differences, such as the role of secure multi-party computation in Google's approach versus the use of masking techniques in Masked LARk to enable private gradients and model updates. The sentence might then introduce the concept of ``masked gradients'' or ``private aggregation,'' leading into a discussion of how these mechanisms ensure that neither the helpers nor the advertising server can infer individual user behavior while still allowing for the computation of useful aggregate statistics. Finally, the paragraph would likely transition into a discussion of the privacy guarantees provided by each approach, potentially introducing concepts like differential privacy, secure computation, or cryptographic guarantees that underpin the security of the system.
\end{thoughtbox}
\end{tcbraster}
\begin{doctextbox}[width=0.72\linewidth,center]{True next 8 tokens (never shown to the \thinker{}) \hfill NLL under \cptstd{}: 3.792}
\begin{Verbatim}[breaklines,breaksymbolleft={},fontfamily=lmtt,fontsize=\scriptsize]
 the impression, click or view has occurred
\end{Verbatim}
\end{doctextbox}
  \caption{\textbf{Example 2, across model size: after RL, Qwen3-8B names the user interaction that the data comes after.} All \thinkers{} are trained at 40M tokens. Before RL, Qwen3-8B names nothing, expecting the next token to be ``processing''; after RL, it expects that ``conversion data is processed after user interaction with ads''. Abridged thoughts are shown in full in \cref{fig:app:thoughts:statml-2}.}
  \label{fig:app:thoughts:statml-2-size}
\end{figure}

\FloatBarrier
\subsubsection{\humanities{}}
\label{app:thoughts:example-humanities}

\begin{figure}[H]
  \centering
\begin{doctextbox}[width=0.72\linewidth,center]{Prefix}
\begin{Verbatim}[breaklines,breaksymbolleft={},fontfamily=lmtt,fontsize=\scriptsize]
 in religion.He also seems to be more prepared to acknowledge the role of religion in the public sphere than in the past.The question is how Habermas conceives the role of religion in the public sphere in these later works.But knowing that he is more open towards the public role of religion does not yet explain what this role is or should be.In this section we therefore explore Habermas's view of
\end{Verbatim}
\end{doctextbox}
\begin{tcbraster}[raster columns=2,raster equal height,raster column skip=4pt,raster row skip=4pt,raster before skip=4pt,raster after skip=4pt]
\begin{thoughtbox}[halign=flush left]{thinkerBase}{Qwen3-4B before RL \hfill 207 tokens, gain $+0.062$}
The text cuts mid-sentence, ending with ``In this section we therefore explore Habermas's view of''. The next token is likely to be a noun that follows ``view of'', such as ``public sphere'' or ``social theory''. Given the context of discussing Habermas's conception of religion in the public sphere, the next word is most likely ``public'' to continue the discussion of the public role of religion. The following tokens would then likely introduce the specific aspect of Habermas's view being explored, such as ``discourse'', ``rationality'', or ``communication''. The structure suggests a continuation of the analysis, so the next few words would logically introduce the specific element of Habermas's theory that is being examined in this section. This would align with the previous discussion about the role of religion in the public sphere and the need to clarify what that role is. Therefore, the next tokens are likely to be ``public discourse'' or ``public rationality'', setting up the focus of the section.
\end{thoughtbox}
\begin{thoughtbox}[halign=flush left]{thinkerRLa}{After Round-1 RL (step 1,856) \hfill 172 tokens, gain $+0.063$}
The text cuts off mid-sentence in the process of introducing the section's focus, specifically the exploration of Habermas's view of \textbf{the role of religion in the public sphere}. The next tokens are likely to continue specifying the topic of the section, perhaps by introducing a key concept, such as ``the public sphere as a site of rational discourse,'' or by referencing a specific argument or text by Habermas, such as ``the lifeworld'' or ``the constitutional state.'' The immediate continuation would likely clarify the theoretical framework being employed---whether it is a critique of religion's exclusion from public discourse, a defense of its potential contribution, or an analysis of its integration into rational communicative action. The next few tokens would therefore introduce the specific theoretical lens through which Habermas is examining religion's role, setting up the rest of the section's argument.
\end{thoughtbox}
\end{tcbraster}
\begin{doctextbox}[width=0.72\linewidth,center]{True next 8 tokens (never shown to the \thinker{}) \hfill NLL under \cptstd{}: 0.276}
\begin{Verbatim}[breaklines,breaksymbolleft={},fontfamily=lmtt,fontsize=\scriptsize]
 the role of religion in the public sphere
\end{Verbatim}
\end{doctextbox}
  \caption{\textbf{\humanities{}, before and after RL: after RL, the \thinker{} names the true continuation almost verbatim.} The thought after RL says that the section explores ``Habermas's view of the role of religion in the public sphere'', which is the true continuation. The phrase also occurs several times in the prefix, and both thoughts help the \predictor{} by about the same amount. There is no Round-2 RL on \humanities{}.}
  \label{fig:app:thoughts:humanities-1}
\end{figure}

\FloatBarrier

\subsection{Most helpful and most harmful thoughts}
\label{app:thoughts:helpful}

Unlike in \S\ref{app:thoughts:qualitative}, here we fix one \thinker{} and one \tpredictor{}: thoughts are generated by the \thinker{} after Round-1 RL, and the \tpredictor{} is the \cptthinkR{1} \predictor{}.
For each validation chunk, we compute how much the thought changes the log-probability of the chunk: the log-probability under the \tpredictor{} given the thought, minus the log-probability under the \lpredictor{} trained by \cptstd{} on the full 40M tokens.
In each figure, we report the NLL of the chunk per token (the negative log-probability summed over the 8 tokens and divided by 8, in nats) under the \lpredictor{} and under the \tpredictor{}.

\subsubsection{\statml{}}
\label{app:thoughts:helpful-statml}

\Cref{fig:app:thoughts:top-1,fig:app:thoughts:top-2} show two examples from the top 1\%, and \cref{fig:app:thoughts:bottom-1,fig:app:thoughts:bottom-2} show two from the bottom 1\%.

\begin{figure}[H]
  \centering
\begin{doctextbox}[]{Prefix}
\begin{Verbatim}[breaklines,breaksymbolleft={},fontfamily=lmtt,fontsize=\scriptsize]
[...] Intuitively, if several coordinates are masked and thus not perturbed, the determinant of the covariance matrix reduces to
\end{Verbatim}
\end{doctextbox}
\begin{thoughtbox}[fontupper=\footnotesize]{thinkerRLa}{Thought from the \thinker{} after Round-1 RL}
The text cuts off mid-sentence in the process of explaining the intuitive implication of the general case of $p \geq 2$ for the bound given by the central Lemma \textbackslash{}ref\{lemma1\}, which extends the specific case of $p = 2$ discussed earlier. The sentence under construction elaborates on the idea that when multiple coordinates are masked---i.e., not perturbed by the sparse random vector $\bar{\mathbf{u}}$---the structure of the covariance matrix of the perturbations changes in a way that reduces its determinant, and this reduction has direct consequences for the expected norm of the perturbations. The earlier discussion established that for $p = 2$, the expected squared norm of the sparse perturbation $\bar{\mathbf{u}}$ equals the number of non-zero entries $\bar{n}$ in the mask, which itself is a function of the sparsity pattern. For general $p \geq 2$, the expected $p$-th power of the norm of $\bar{\mathbf{u}}$ would depend on the covariance structure of the perturbations, which is determined by the mask $\mathbf{m}$ and the properties of the sparse random vector. The sentence continues to explain that when coordinates are masked, the covariance matrix of $\bar{\mathbf{u}}$ is not the full identity matrix but a sparse version where the masked coordinates have zero variance, leading to a covariance matrix that is diagonal with non-zero entries only in the positions corresponding to the unmasked coordinates. This sparsification reduces the determinant of the covariance matrix, which in turn affects the expected norm of the perturbations, thereby influencing the iteration complexity bounds in the convergence analysis of sparse stochastic zeroth-order optimization methods. The explanation aims to make precise the relationship between the sparsity of the perturbations, the structure of the covariance matrix, and the resulting bounds on the expected norm, thereby grounding the general case in the intuition developed for the specific case of $p = 2$. The sentence thus elaborates on how the determinant of the covariance matrix, through its relation to the expected norm of the perturbations, becomes a key factor in understanding the iteration complexity when applying sparse random perturbations in optimization algorithms.
\end{thoughtbox}
\begin{doctextbox}[]{True next 8 tokens \hfill NLL per token, thoughtless: 1.54, thoughtful: 1.33}
\begin{Verbatim}[breaklines,breaksymbolleft={},fontfamily=lmtt,fontsize=\scriptsize]
 a product of variances of the un
\end{Verbatim}
\end{doctextbox}
  \caption{\textbf{Top 1\%, example 1: the thought works out the answer.} The thought reasons that masked coordinates have zero variance, so the covariance matrix is diagonal with non-zero entries only for the unmasked coordinates. The determinant of such a matrix is the product of those entries, which is what the text goes on to say (``a product of variances of the un[masked]\ldots'').}
  \label{fig:app:thoughts:top-1}
\end{figure}

\begin{figure}[H]
  \centering
\begin{doctextbox}[]{Prefix}
\begin{Verbatim}[breaklines,breaksymbolleft={},fontfamily=lmtt,fontsize=\scriptsize]
[...] in general, since the MAB TS only works when the rewards of the candidate hyper-parameters in the tuning set stay stationary over time.
For hyper
\end{Verbatim}
\end{doctextbox}
\begin{thoughtbox}[fontupper=\footnotesize]{thinkerRLa}{Thought from the \thinker{} after Round-1 RL}
The text cuts off mid-sentence in the process of explaining the specific content of the sentence that begins with ``For hyper,'' which is introducing the next topic or elaboration that follows the previous explanation of the method's limitations. The sentence that was cut off continues the discussion initiated by the prior sentence, which described a method where hyper-parameters are treated as ``arms'' in a multi-armed bandit (MAB) setup, specifically using a Thompson Sampling (TS) algorithm to select parameters for a contextual bandit algorithm, but noted that this approach lacks theoretical guarantees because the rewards from candidate hyper-parameters in a tuning set may not remain stationary over time. The sentence that was cut off begins ``For hyper-'' and is therefore likely explaining the nature of the hyper-parameters in more detail---perhaps by specifying what exactly is meant by ``hyper-parameters'' in this context, perhaps by identifying the types of hyper-parameters being considered, or by explaining the role of the tuning set in relation to these hyper-parameters. It might be elaborating on the relationship between the stationary rewards and the selection of hyper-parameters, perhaps by explaining why the stationary rewards are a necessary condition for the MAB TS algorithm to work in this context, or by discussing the implications of non-stationary rewards for the method's theoretical guarantees. The sentence is likely providing a clarification or further explanation that ties together the previous discussion of the method's limitations with the specific characteristics of the hyper-parameters and their rewards in the setup being described. The continuation would thus elaborate on the technical aspects of the hyper-parameters, their rewards, and how these factors influence the applicability of the MAB TS algorithm in the context of hyper-parameter tuning for a contextual bandit algorithm.
\end{thoughtbox}
\begin{doctextbox}[]{True next 8 tokens \hfill NLL per token, thoughtless: 2.11, thoughtful: 1.85}
\begin{Verbatim}[breaklines,breaksymbolleft={},fontfamily=lmtt,fontsize=\scriptsize]
-parameter selections in contextual bandit problems,
\end{Verbatim}
\end{doctextbox}
  \caption{\textbf{Top 1\%, example 2: the thought brings back the right terms.} The thought completes ``hyper'' as ``hyper-parameters'' and recalls from earlier in the document that they are being selected for a contextual bandit algorithm. The true chunk uses these terms (``-parameter selections in contextual bandit problems'').}
  \label{fig:app:thoughts:top-2}
\end{figure}

\begin{figure}[H]
  \centering
\begin{doctextbox}[]{Prefix}
\begin{Verbatim}[breaklines,breaksymbolleft={},fontfamily=lmtt,fontsize=\scriptsize]
[...] \subsection{Related Datasets}
The two most benchmarked word-level language modelling datasets either stress the modelling of stand
\end{Verbatim}
\end{doctextbox}
\begin{thoughtbox}[fontupper=\footnotesize]{thinkerRLa}{Thought from the \thinker{} after Round-1 RL}
The text cuts off mid-sentence in the process of explaining the two most benchmarked word-level language modelling datasets that stress the modelling of stand... The sentence is introducing two datasets that are currently the most prominent in the field of word-level language modelling, datasets that emphasize the challenge of modelling ``stand'' --- though the sentence is cut off before specifying what ``stand'' refers to here. The context establishes that the passage is discussing datasets used for evaluating language models, particularly in the domain of word-level modelling, and that the authors are introducing a new benchmark called PG-19. The sentence under consideration continues to introduce the two existing datasets that have been widely used for this purpose, explaining their characteristics or the specific challenges they present in the context of word-level language modelling. The sentence would likely elaborate on the nature of these datasets --- perhaps by naming them, describing their size, the types of texts they contain, the length of the contexts they involve, or the specific aspects of word-level modelling they emphasize. For example, it might mention that these datasets are known for their long sequences, their diversity of text types, or their particular focus on rare words or complex syntactic structures, thereby setting up the rationale for introducing the new PG-19 benchmark as a larger and more comprehensive alternative. The sentence would thus serve to contextualize the new benchmark by contrasting it with the existing ones, explaining why PG-19 is an improvement or a necessary extension in the field of long-context sequence modelling. The continuation would elaborate on the features of the two existing datasets that make them significant in the field, thereby providing the background needed to justify the introduction of the new benchmark.
\end{thoughtbox}
\begin{doctextbox}[]{True next 8 tokens \hfill NLL per token, thoughtless: 1.72, thoughtful: 1.90}
\begin{Verbatim}[breaklines,breaksymbolleft={},fontfamily=lmtt,fontsize=\scriptsize]
-alone sentences (Billion Word Benchmark from
\end{Verbatim}
\end{doctextbox}
  \caption{\textbf{Bottom 1\%, example 1: the thought points the wrong way.} The thought does not complete ``stand'' as ``stand-alone'' and says its meaning is unclear. It then suggests the two datasets are known for long sequences, whereas the text describes one of them as modelling stand-alone sentences.}
  \label{fig:app:thoughts:bottom-1}
\end{figure}

\begin{figure}[H]
  \centering
\begin{doctextbox}[]{Prefix}
\begin{Verbatim}[breaklines,breaksymbolleft={},fontfamily=lmtt,fontsize=\scriptsize]
[...] As the agent learns the optimal policy, each layer converges with a high probability to a particular quantization bitwidth.
\end{Verbatim}
\end{doctextbox}
\begin{thoughtbox}[fontupper=\footnotesize]{thinkerRLa}{Thought from the \thinker{} after Round-1 RL}
The text cuts off mid-sentence in the process of explaining the results of the agent's learning in the context of layer-wise quantization bitwidths. The sentence under construction continues to describe the progression of the agent's learning: it has established that as the agent learns the optimal policy, each layer converges with high probability to a particular quantization bitwidth, and now it elaborates on the nature of that convergence, perhaps by specifying the patterns or mechanisms through which layers achieve their bitwidths, maybe by explaining the relationship between the agent's learning process and the resulting bitwidth assignments, perhaps by describing the statistical or computational characteristics of the convergence process, such as the rate at which layers converge, the variability among layers in their convergence behavior, or the factors that influence which layers converge to which bitwidths. The sentence may also introduce further details about the experimental setup or the theoretical framework that underlies the agent's ability to determine bitwidths for different layers, perhaps by explaining the role of the reward function in guiding the convergence, or by describing the interaction between the agent's policy learning and the structural properties of the neural networks being quantized. The continuation would elaborate on the empirical or theoretical basis for the observed convergence behavior, perhaps by referencing earlier discussions of the reward function's design, the structure of the neural networks, or the specific algorithms (like PPO) that the agent employs in its learning process. The sentence is explaining the learning dynamics that lead to the layer-wise bitwidth assignments, providing context for the earlier statements about the bitwidths of different networks like MobileNet and ResNet-20, and setting up for further discussion of the implications of these bitwidth assignments for accuracy, efficiency, or other network properties.
\end{thoughtbox}
\begin{doctextbox}[]{True next 8 tokens \hfill NLL per token, thoughtless: 0.02, thoughtful: 0.43}
\begin{Verbatim}[breaklines,breaksymbolleft={},fontfamily=lmtt,fontsize=\scriptsize]
 
As shown in the \bench{
\end{Verbatim}
\end{doctextbox}
  \caption{\textbf{Bottom 1\%, example 2: the thought misreads where the text stops.} The prefix ends at the end of a sentence, but the thought says the text ``cuts off mid-sentence'' and predicts that the sentence continues. The text instead starts a new paragraph, which the \lpredictor{} predicts well without a thought.}
  \label{fig:app:thoughts:bottom-2}
\end{figure}

\subsubsection{\humanities{}}
\label{app:thoughts:helpful-humanities}

We repeat the procedure on \humanities{}, with thoughts from the \thinker{} after Round-1 RL (step 1,856) and the \cptthinkR{1} \predictor{}.
Over all 2{,}485{,}504 validation chunks, the top 1\% of chunks have gains of at least \(+0.157\) nats per token and the bottom 1\% have gains of at most \(-0.145\), narrower tails than on \statml{}.
\Cref{fig:app:thoughts:hum-top-1,fig:app:thoughts:hum-top-2} show two examples from the top 1\%.
In the bottom tail, the most common failure is generic drift, where the thought predicts the topic rather than the next words. Other failures include a misread cut and a concrete but wrong guess.
\Cref{fig:app:thoughts:hum-bottom-1,fig:app:thoughts:hum-bottom-2} show one typical example of each of the two main failure types.

\begin{figure}[tbp]
  \centering
\begin{doctextbox}[]{Prefix}
\begin{Verbatim}[breaklines,breaksymbolleft={},fontfamily=lmtt,fontsize=\scriptsize]
[...] the eve of Yom Kippur, he stands outside and gazes at, but does not enter, the synagogue in which he had once written Torah scrolls. A straightforward realistic narrative, it seems, but it does provoke a degree of hesitation. Strange characters appear on the scene; the protagonist's beloved late teacher's house is now inhabited by ghosts, the child clothes herself with her long hair and utters gnomic words of wisdom. The story could comply with
\end{Verbatim}
\end{doctextbox}
\begin{thoughtbox}[fontupper=\footnotesize]{thinkerRLa}{Thought from the \thinker{} after Round-1 RL (step 1,856)}
The text cuts off mid-sentence in the middle of a discussion of Agnon's story ``Im kenissat hayom,'' specifically in the phrase ``The story could comply with'' --- the next tokens would likely continue explaining whether this story fits within \textbf{Todorov's definition of the Fantastic}, perhaps by analyzing the supernatural elements (ghosts, the child's supernatural speech) and the narrative's tension between realism and \textbf{the uncanny}. The author is likely to delve into how the story's apparent realism is undercut by these elements, and whether the reader's hesitation aligns with Todorov's criteria, particularly the third condition of rejecting allegorical or poetic interpretations. The next few tokens would probably elaborate on this analysis, perhaps by referencing specific details of the story or contrasting it with other examples of fantasy or surrealism. The immediate focus remains on applying Todorov's framework to Agnon's work, testing the boundaries of his theory in a specific literary case.
\end{thoughtbox}
\begin{doctextbox}[]{True next 8 tokens \hfill NLL per token, thoughtless: 0.74, thoughtful: 0.32}
\begin{Verbatim}[breaklines,breaksymbolleft={},fontfamily=lmtt,fontsize=\scriptsize]
 Todorov's definition of the Unc
\end{Verbatim}
\end{doctextbox}
  \caption{\textbf{\humanities{}, top 1\%, example 1: the thought brings back the theory that the paper set up.} The prefix ends ``The story could comply with''. The thought recalls ``Todorov's definition of the Fantastic'' from earlier in the paper and names ``the uncanny''; the text continues ``Todorov's definition of the Unc[anny]''.}
  \label{fig:app:thoughts:hum-top-1}
\end{figure}

\begin{figure}[tbp]
  \centering
\begin{doctextbox}[]{Prefix}
\begin{Verbatim}[breaklines,breaksymbolleft={},fontfamily=lmtt,fontsize=\scriptsize]
016).Many analyses focus on the problem of multi-banking among companies (Bennouri et al., 2017;Carletti et al., 2007;Ongena & Smith, 2000), but there is
\end{Verbatim}
\end{doctextbox}
\begin{thoughtbox}[fontupper=\footnotesize]{thinkerRLa}{Thought from the \thinker{} after Round-1 RL (step 1,856)}
The text cuts off mid-sentence in the middle of a list of references, specifically after the phrase ``there is'' in the sentence that begins with ``but there is''. The next tokens are likely to continue the sentence that was interrupted, elaborating on the claim that while many analyses focus on multi-banking, there is \textbf{a gap or another aspect of the problem that has not been sufficiently addressed}. The next few tokens would probably introduce a contrasting point, such as ``however, there is a growing body of research that examines...'' or ``but there is also evidence that...'' to continue the argument or introduce a new dimension to the discussion. The sentence is likely to expand on the idea of \textbf{under-researched areas} or alternative perspectives within the topic of multi-banking among companies.
\end{thoughtbox}
\begin{doctextbox}[]{True next 8 tokens \hfill NLL per token, thoughtless: 2.73, thoughtful: 2.47}
\begin{Verbatim}[breaklines,breaksymbolleft={},fontfamily=lmtt,fontsize=\scriptsize]
 a lack of consumer research on this issue
\end{Verbatim}
\end{doctextbox}
  \caption{\textbf{\humanities{}, top 1\%, example 2: the thought anticipates a research gap.} After ``but there is'', the thought expects ``a gap or another aspect of the problem that has not been sufficiently addressed'' and ``under-researched areas''; the text continues ``a lack of consumer research on this issue''. The thought wrongly says that the cut is inside a list of references.}
  \label{fig:app:thoughts:hum-top-2}
\end{figure}

\begin{figure}[tbp]
  \centering
\begin{doctextbox}[]{Prefix}
\begin{Verbatim}[breaklines,breaksymbolleft={},fontfamily=lmtt,fontsize=\scriptsize]
[...] are imminent (or have occurred) to generate guilt and shame, but begins to do so when we take cognitive steps towards such actions, for example, by considering or committing to intentions, policies, or conceptions of the good life that motivate and make sense of.Indeed, given the intimate connection between action and cognition, this is what we would expect from a conscience effectively fulfilling its function.The internalised moral values
\end{Verbatim}
\end{doctextbox}
\begin{thoughtbox}[fontupper=\footnotesize]{thinkerRLa}{Thought from the \thinker{} after Round-1 RL (step 1,856)}
The text cuts off mid-sentence in the middle of a discussion about the internalised moral values that conscience is tied to, specifically in the context of \textbf{the housewife example}. The next tokens are likely to continue explaining how internalised moral values are connected to the internalisation process McLeod describes, perhaps by elaborating on how these values \textbf{are formed, maintained, or challenged} through conscience. The immediate continuation would clarify the relationship between internalised values and the reflective retooling process, perhaps by addressing how conscience interacts with these values in the context of moral growth or conflict. The author is likely to delve into the mechanics of how internalised values are shaped by conscience, perhaps by contrasting them with inauthentic values or by exploring how they can be both a source of motivation and a barrier to change. The next few tokens would probably define or elaborate on the role of internalised moral values in the dynamic view, setting up a more detailed analysis of how conscience functions in relation to them.
\end{thoughtbox}
\begin{doctextbox}[]{True next 8 tokens \hfill NLL per token, thoughtless: 3.00, thoughtful: 3.23}
\begin{Verbatim}[breaklines,breaksymbolleft={},fontfamily=lmtt,fontsize=\scriptsize]
 making the wife feel guilt and shame about
\end{Verbatim}
\end{doctextbox}
  \caption{\textbf{\humanities{}, bottom 1\%, example 1: the thought stays at the level of the topic.} This is the most common failure. The thought even names ``the housewife example'', but then expects an abstract account of how internalised values ``are formed, maintained, or challenged''; the text instead returns to the example: ``making the wife feel guilt and shame about''.}
  \label{fig:app:thoughts:hum-bottom-1}
\end{figure}

\begin{figure}[tbp]
  \centering
\begin{doctextbox}[]{Prefix}
\begin{Verbatim}[breaklines,breaksymbolleft={},fontfamily=lmtt,fontsize=\scriptsize]
[...] mentioned in the chapter X of the OAS Charter can request advisory opinions from the Court on distinct topics (e.g., interpretation of the American Convention or of other treaties relating to the protection of human rights in the American States with the American Convention or other human rights treaties).The Court has also been developing, in recent years, a remarkable practice on provisional or interim measures of protection 18 .
Out of the 
\end{Verbatim}
\end{doctextbox}
\begin{thoughtbox}[fontupper=\footnotesize]{thinkerRLa}{Thought from the \thinker{} after Round-1 RL (step 1,856)}
The text cuts off mid-sentence in the middle of a list or enumeration, specifically after ``Out of the'' in the context of a discussion about the Court's practices. The next tokens are likely to continue the enumeration of cases or examples related to the Court's advisory opinions or provisional measures, perhaps listing specific instances, numbers, or references to cases where the Court has issued advisory opinions or provisional measures. The immediate continuation would probably introduce a specific example or a statistical reference, such as ``\textbf{out of the 150 advisory opinions issued in the last decade,}'' or ``\textbf{out of the 30 cases involving provisional measures,}'' followed by a further explanation or breakdown of those cases. The next few tokens would likely provide a concrete example or data point to illustrate the point being made about the Court's role in advisory opinions and provisional measures.
\end{thoughtbox}
\begin{doctextbox}[]{True next 8 tokens \hfill NLL per token, thoughtless: 2.59, thoughtful: 2.77}
\begin{Verbatim}[breaklines,breaksymbolleft={},fontfamily=lmtt,fontsize=\scriptsize]
23 States Parties, only Grenada
\end{Verbatim}
\end{doctextbox}
  \caption{\textbf{\humanities{}, bottom 1\%, example 2: the thought makes a concrete wrong guess.} After ``Out of the'', the thought expects a count of cases (``out of the 150 advisory opinions'', ``out of the 30 cases involving provisional measures''), but the text counts countries: ``23 States Parties, only Grenada''. The ``18'' in the prefix is a footnote marker.}
  \label{fig:app:thoughts:hum-bottom-2}
\end{figure}
\FloatBarrier

\subsection{Could the \thinker{} leak memorized text?}
\label{app:thoughts:contamination}

A potential concern with Qwen3-4B is that it may have been additionally post-trained on arXiv or related data that the base model was not.
Contamination or memorization could then cause the \thinker{}'s thoughts to leak information that the \tpredictor{} would not know.
The observed gains would then come from additional data rather than from thinking.
However, we do not see any obvious examples of memorization leakage when generating from Qwen3-4B.

This would only be a problem if Qwen3-4B elicits knowledge of the validation documents that Qwen3-4B-Base does not have.
If the \thinker{} merely elicits knowledge that Qwen3-4B-Base also possesses but does not readily express, the gain is a legitimate benefit of thinking.
All Qwen3 models are trained on the same pretraining data, and Qwen3-4B is obtained from Qwen3-4B-Base by strong-to-weak distillation from a larger teacher, first offline and then on-policy \citep{yang2025qwen3}; the post-training pipeline consists of a long chain-of-thought cold start, reasoning RL, thinking-mode fusion, and general RL.
These stages seem unlikely to expose knowledge of the \statml{} validation documents.

\section{Likelihood-based RL against an untrained \predictor{}}
\label{app:controls}

In this section, we ablate performing RL against a \predictor{} that has not been warmstarted to use thoughts, as in prior work \citep{zelikman2024quietstar, hatamizadeh2025rlp}.
We consistently find that thoughts collapse in length and become uninformative, and do not help prediction.
By contrast, we find that when warmstarting, thoughts are useful to prediction even before RL, and RL leads to thoughts growing (though not exploding) in length and retaining their coherency, and that how useful a thought is before warmstarting to prediction is almost entirely uncorrelated with how useful it is after warmstarting to prediction.

\subsection{Prepending versus interjecting thoughts}
\label{app:controls:append}
\begin{figure}[H]
  \centering
  \begin{subfigure}[b]{0.57\linewidth}
    \centering
    \includegraphics[width=\linewidth]{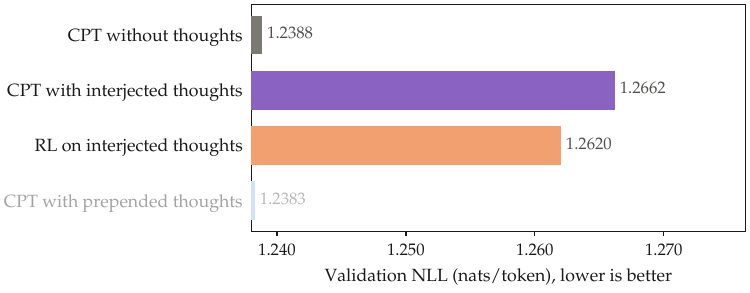}
    \caption{Final validation NLL}
    \label{fig:app:interjected:bars}
  \end{subfigure}\hfill
  \begin{subfigure}[b]{0.36\linewidth}
    \centering
    \includegraphics[width=\linewidth]{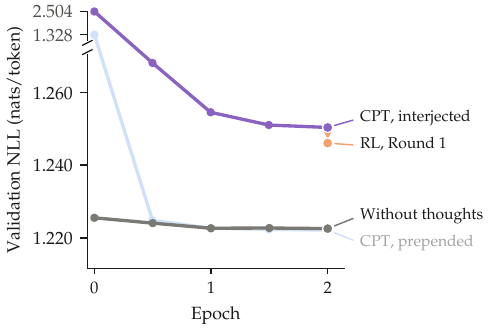}
    \caption{NLL versus CPT epochs}
    \label{fig:app:interjected:cpt}
  \end{subfigure}\\[6pt]
  \begin{subfigure}[b]{0.8\linewidth}
    \centering
    \includegraphics[width=\linewidth]{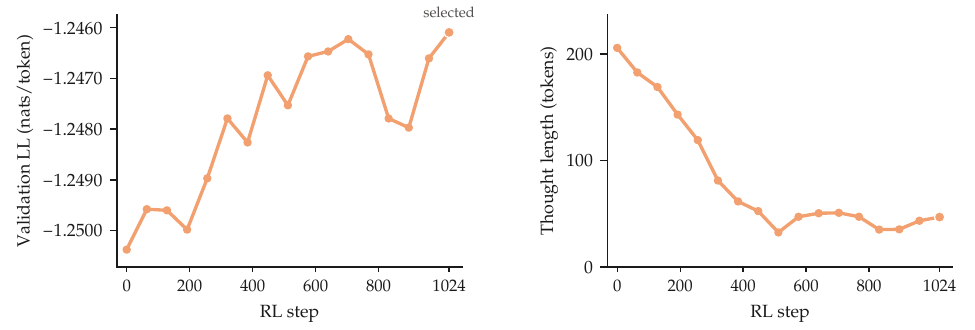}
    \caption{RL against the \predictor{} trained with interjected thoughts}
    \label{fig:app:interjected:rl}
  \end{subfigure}
  \caption{\textbf{Interjecting the thought between the prefix and the target makes prediction far worse than prepending it, even after training.}
  (\subref{fig:app:interjected:bars}) Validation NLL after two epochs of \cptstd{}, \cptthink{} with interjected thoughts, RL on interjected thoughts, and \cptthink{} with prepended thoughts (faded).
  (\subref{fig:app:interjected:cpt}) The same runs over CPT epochs, with the result of RL marked at the final epoch.
  (\subref{fig:app:interjected:rl}) Validation log-likelihood (left) and mean thought length (right) during RL against the \predictor{} trained with interjected thoughts.
  Bars use the full validation set (\texttt{stride1}), and curves use the \texttt{stride32} subset (\S\ref{app:exp:eval}).}
  \label{fig:app:interjected}
\end{figure}

Throughout the paper, we prepend each thought to the prefix (\S\ref{app:exp:cpt}).
Here we instead interject the thought between the prefix and the target, as \(\prefix{j}\)$\oplus$\texttt{[thought]}, and predict \(\chunk{j}\) after it, in the setting of our case study (\statml{}, 40M tokens, Qwen3-4B) and otherwise following the same pipeline.
We found that interjecting the thought in this way severely interferes with the model's ability to predict the next tokens: even after training, it performs much worse than standard training (\cref{fig:app:interjected}).
Before training, the interjected thoughts raise the validation NLL to 2.50 nats per token, compared with 1.33 for prepended thoughts (both on the \texttt{stride32} subset; \cref{fig:app:interjected:cpt}), and after two epochs of CPT the \predictor{} still reaches only 1.2662, far worse than both \cptstd{} (1.2388) and \cptthink{} with prepended thoughts (1.2383).
RL against this \predictor{} improves its validation NLL only slightly, from 1.2662 to 1.2620 nats per token, while the thoughts shrink from about 200 tokens to about 50, unlike the thoughts of RL against a prepended \predictor{} (\S\ref{app:results:rl-curves}).
We hypothesize that this is because the thought separates the prediction target from its local context, leading to a large jump in position ids.
We believe that, with enough training, the model could learn to adapt to interjected thoughts and perform similarly to prepending; prior work on pause tokens \citep{goyal2024pause} shows that training a model enough with relocated targets lets it match and, with the benefit of additional computation, outperform standard prediction.

\subsection{RL against an untrained \predictor{} fails}
\label{app:controls:untrained}

To demonstrate the importance of training the \tpredictor{} before likelihood-based RL, we ablate by attempting \rlthink{} against a \tpredictor{} that has not been trained to use thoughts.

Specifically, we take \basemodel{} without any additional training and condition it on the thought by prepending it as before (\S\ref{app:exp:cpt}), with the only difference being that \tok{note} and \tok{/note} are simply written out as ordinary text, rather than represented via new tokens with entirely untrained token embeddings.
Other methods of conditioning the base model on the thought in addition to the prefix led to equally poor or even worse log-likelihoods.
We then train \postmodel{} with RL against this untrained \tpredictor{}, using an otherwise identical setup (\S\ref{app:exp:rl}), and compare against \basemodel{}'s prediction of the text with no thoughts and no additional training.

\begin{figure}[tbp]
  \centering
  \includegraphics[width=0.8\linewidth]{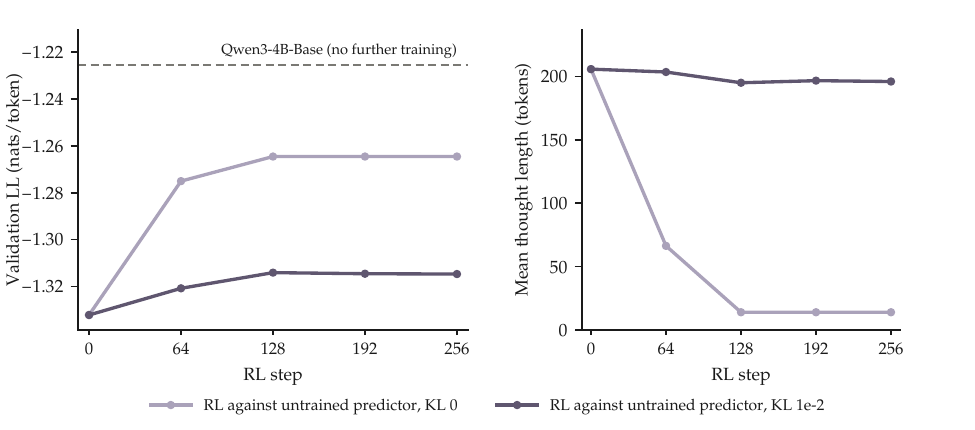}
  \caption{\textbf{RL against an untrained \tpredictor{} never recovers the base model's own prediction.}
  \textbf{Left}: validation log-likelihood of the chunk under \basemodel{} conditioned on the \thinker{}'s thoughts, over RL steps, without a KL penalty and with a KL penalty of coefficient \(10^{-2}\).
  The dashed line is \basemodel{} predicting with no thought.
  \textbf{Right}: mean length, in tokens, of the thoughts sampled for the validation chunks.
  Without a KL penalty, the thoughts collapse to a single fixed sequence within 128 steps.
  \subsetnote{}}
  \label{fig:app:untrained-rewarder}
\end{figure}

Without a KL penalty, the thoughts collapse within 128 steps, and every sampled thought becomes the same 16-token sequence, ``The text stops there. Write your note about the next 8 tokens'', echoing the prompt chat template (\cref{fig:app:prompt}).
Moreover, the log-likelihood is dramatically worse than even the base model's prediction (\cref{fig:app:untrained-rewarder}).
We find that injecting \emph{any thought} into the base model's context leads to worse prediction than predicting with no thought at all.
We attribute this to the disruption of the context: the base model has never been trained to predict a continuation from a context into which a thought has been inserted.
The short sequence that the thoughts collapse to is not helpful so much as it appears to be less disruptive than other thoughts.

By contrast, we find repeatedly (\S\ref{sec:results}) that a \predictor{} trained to use thoughts readily beats prediction without thoughts, even when the latter has itself been trained by \cptstd{}.
In warmstart CPT, these thoughts are sampled from the same distribution (sampled from Qwen3-4B) as they are when we begin this ablation. The only difference is in the \predictor{}'s ability to take advantage of the thoughts.

The failure of RL and the poor log-likelihoods yielded by the untrained \tpredictor{} suggest that its rewards are dominated by the disruption of the base model's prediction, which drowns out the real signal carried by the thoughts.
This reflects similar findings by \citet{kwiatkowski2026likelihood}, where RL against log-likelihood rewards was found to sometimes collapse the thoughts and fail to improve log-likelihood.

With a KL penalty toward the initial \thinker{} (coefficient \(10^{-2}\)), the thoughts expectedly remain closer to their initial distribution.
While they improve slightly from step 0, they plateau quickly and perform dramatically worse than even the trivially useless collapsed thoughts.

We take this as evidence that the log-likelihood rewards yielded by a \tpredictor{} that has not been trained on thoughts are not useful for compression, and are not particularly useful targets for RL.

\subsection{Do rewards from an untrained \predictor{} reflect a thought's usefulness?}
\label{app:controls:reward-correlation}

\S\ref{app:controls:untrained} demonstrates that RL against an untrained \tpredictor{} fails.
Here we examine the likelihood rewards themselves, and examine whether the log-likelihood that an untrained \tpredictor{} assigns under a thought reflects the utility of that thought to prediction once the \predictor{} has been trained to use it.

\begin{figure}[H]
  \centering
  \begin{subfigure}[t]{0.45\linewidth}
    \centering
    \includegraphics[width=\linewidth]{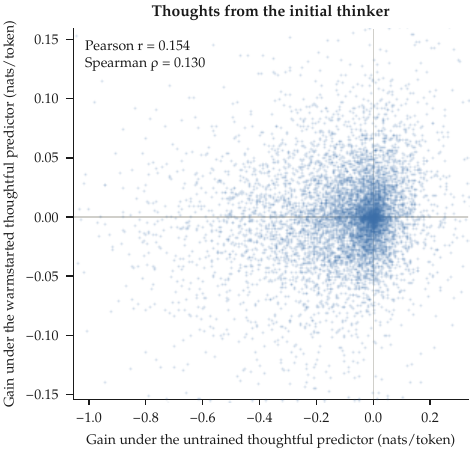}
    \caption{Thoughts from the initial \thinker{}: gain under the untrained \tpredictor{} against gain under the warmstarted \tpredictor{}.}
    \label{fig:app:gain-correlation:untrained}
  \end{subfigure}\hfill
  \begin{subfigure}[t]{0.45\linewidth}
    \centering
    \includegraphics[width=\linewidth]{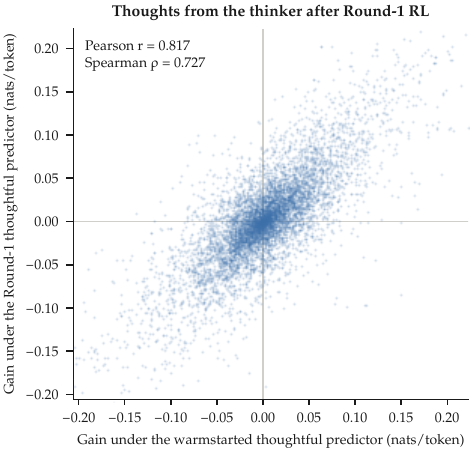}
    \caption{Thoughts from the \thinker{} after \rlthinkR{1}: gain under the warmstarted \tpredictor{} against gain under the \tpredictor{} after \cptthinkR{1}.}
    \label{fig:app:gain-correlation:trained}
  \end{subfigure}
  \caption{\textbf{The gain of a thought under an untrained \tpredictor{} is almost uncorrelated with its gain under a trained one, whereas its gains under two trained \tpredictors{} often agree.}
  Each point is one validation chunk, and both axes of a panel use the same thought for that chunk.
  The gain is the NLL of the chunk without the thought minus its NLL with the thought, so that positive values mean that the thought helps.
  \subsetnote{}}
  \label{fig:app:gain-correlation}
\end{figure}

For each chunk of the validation set, we measure the \emph{gain} of a thought to a \predictor{}: the NLL of the chunk without the thought, minus its NLL when the \predictor{} conditions on the thought, in nats per token, so that a positive gain means that the thought helps.
For the untrained \tpredictor{} of \S\ref{app:controls:untrained}, the NLL without the thought is that of \basemodel{} itself; for a trained \tpredictor{}, it is that of the \lpredictor{} trained by \cptstd{} on the same 40M tokens.
\Cref{fig:app:gain-correlation} plots, for each chunk, the gain of one thought under two different \predictors{}; within each panel, both \predictors{} condition on the same thought.

In \cref{fig:app:gain-correlation:untrained}, the thoughts are sampled from the initial \thinker{}, and we compare their gain under the untrained \tpredictor{} with their gain under the warmstarted \tpredictor{}, which is trained on thoughts from this same \thinker{}.
The two are almost uncorrelated (Pearson \(r = 0.154\), Spearman \(\rho = 0.130\)).
The rewards yielded by the untrained \tpredictor{} are not only far worse on average, but also carry almost no information about which thoughts a trained \predictor{} finds useful.
This further suggests that likelihood rewards from a \predictor{} that has not been trained to leverage thoughts do not reflect the true utility of a thought to prediction, and are therefore of little use as a signal for improving the \thinker{}.

In \cref{fig:app:gain-correlation:trained}, the thoughts are sampled from the \thinker{} after \rlthinkR{1}, and we compare their gain under the warmstarted \tpredictor{}, against which these thoughts were rewarded, with their gain under the \tpredictor{} after \cptthinkR{1}, which is trained on them.
The gains are clearly correlated (Pearson \(r = 0.817\), Spearman \(\rho = 0.727\)).
The points lie higher under the Round-1 \predictor{}, as it is substantially stronger overall, but a thought that helps one \predictor{} often helps the other.
We do not expect or need the two to be perfectly correlated, since each \predictor{} leverages some thoughts better and others worse.
Nevertheless, this continuity suggests that the rewards of a trained \tpredictor{} better reflect the true utility of a thought to prediction.

\subsection{RL with a \thinker{} and \predictor{} that share parameters}
\label{app:controls:rlp}

In \S\ref{app:controls:untrained}, the \thinker{} and the \tpredictor{} are separate models, and the \tpredictor{} is held fixed throughout RL.
RLP \citep{hatamizadeh2025rlp} instead uses a single network in both roles: the same parameters generate a thought and then score the next token of the document conditioned on it. In this section, we try to port RLP as closely as possible to our setting.
Across all variants we test, RL increases the reward, but not because the thoughts become more useful: the thoughts collapse in length and content until they carry little information, and qualitatively they degrade into text that does not help predict the next token.
At no point in any run does conditioning on a thought predict the next token as well as \basemodel{} does with no thought at all.

\paragraph{Objective.}
RLP rewards a thought by the log-likelihood of the next token under the current parameters conditioned on that thought, relative to the log-likelihood of the same token under an exponential moving average (EMA) of the parameters with no thought.
For a document prefix \(x_{<t}\), its true next token \(x_t\), and the \(i\)-th of \(G\) thoughts \(z^{(i)}\) sampled for that prefix, we render the reward in our notation as
\[
    r_i = \log p_\theta (x_t \mid x_{<t}, z^{(i)}) - \log p_{\theta_{\textrm{EMA}}}(x_t \mid x_{<t}),
\]
where \(\theta_{\textrm{EMA}}\) is initialized to \(\theta\) and updated after every optimizer step as \(\theta_{\textrm{EMA}} \leftarrow \tau \theta_{\textrm{EMA}} + (1-\tau)\theta\), with \(\tau = 0.999\).
RLP calculates its advantages with RLOO as
\[
    A_i = \frac{G}{G-1} \left( r_i - \frac{1}{G} \sum_{i'=1}^G r_{i'} \right).
\]
However, because of the RLOO baseline, the EMA teacher's contribution to the reward, which is constant across the group, cancels, so that the EMA teacher can be removed from the reward computation without affecting the advantage:
\begin{align*}
    A_i &= \frac{G}{G-1} \left(\vphantom{\sum_{i'=1}^G}
        \left( \log p_\theta (x_t \mid x_{<t}, z^{(i)}) - \xcancel{\log p_{\theta_{\textrm{EMA}}}(x_t \mid x_{<t})} \right)
    \right.
\\ &\phantom{{}= \frac{G}{G-1} \left(\vphantom{\sum_{i'=1}^G}\right.}
    \left. {} - \frac{1}{G} \sum_{i'=1}^G
        \left( \log p_\theta (x_t \mid x_{<t}, z^{(i')}) - \xcancel{\log p_{\theta_{\textrm{EMA}}}(x_t \mid x_{<t})} \right)
    \right)
\\ &=
    \frac{G}{G-1} \left(
        \log p_\theta (x_t \mid x_{<t}, z^{(i)})
    - \frac{1}{G} \sum_{i'=1}^G
        \log p_\theta (x_t \mid x_{<t}, z^{(i')})
    \right).
\end{align*}
This is exactly the advantage obtained if the rewards were instead calculated without the EMA teacher, as
\[
    \hat{r}_i = \log p_\theta (x_t \mid x_{<t}, z^{(i)}).
\]
No gradients are taken through the advantages, so identical advantages yield an identical gradient. We therefore omit the EMA teacher from our experiments, as it does not change the objective.
A notable feature of the objective is that because no gradient is taken through the reward, the shared parameters are trained only to produce high-reward thoughts. The rewards themselves depend on the model retaining its next-token prediction capabilities, though the objective provides no explicit incentive for preserving them.

\paragraph{Training.}
\Cref{tab:app:rlp-hparams} compares our setup with RLP's.
As in RLP, \basemodel{} both generates the thoughts and scores them, and is trained without a KL penalty or format penalty.
We sample with temperature \(0.7\) up to a maximum of 2{,}048 tokens, using RLP's prompt, except that we prefill the assistant turn with \texttt{<think>\textbackslash n} (\cref{fig:app:rlp-prompt}), as we found otherwise that the rate of instruction compliance was low.
\begin{figure}[H]
\begin{tcolorbox}[edcode,unbreakable]
\begin{Verbatim}[breaklines,fontfamily=lmtt,fontsize=\footnotesize,commandchars=@\[\]]
<|im_start|>system
You are a continuation-and-reasoning assistant. You receive the prefix of a context, problem, solution, or derivation. First, briefly think between <think> and </think> about what should come next. Then, after </think>, continue the text in the SAME style as the prefix (notation, LaTeX, tone), focusing on the next few steps rather than jumping to a final boxed answer. Do not restate the question or add meta commentary; simply continue the content.<|im_end|>
<|im_start|>user
@edph[(the text prefix inserted verbatim here)]<|im_end|>
<|im_start|>assistant
<think>
\end{Verbatim}
\end{tcolorbox}
\caption{\textbf{RLP prompt, with a prefilled \texttt{<think>} to improve compliance.}}
\label{fig:app:rlp-prompt}
\end{figure}
We find that \basemodel{} yields long but largely relevant thoughts from this prompt.
Like RLP, we use a single target token per document, drawn uniformly at random.
To provide as many fresh documents as possible, we let RL draw on our largest \statml{} training set, the full 160M tokens, four times the 40M tokens of our case study (\S\ref{sec:results:main}). Each batch contains 64 distinct documents, and each epoch reshuffles the documents and draws fresh target tokens.
We compute advantages with RLOO without standard-deviation normalization, as RLP does, and take one fully on-policy optimizer step per batch.
RLP normalizes the loss of each thought by its length \(|z^{(i)}|\) in tokens; we run with this normalization, and also ablate turning it off, as in our main RL experiments (\S\ref{app:exp:rl}).
For computational feasibility, we use 64 prompts per step with 8 rollouts each, as in our main RL experiments, and we sweep the learning rate over \(\{3\times10^{-7}, 7\times10^{-7}\}\). Learning rates lower than \(3\times10^{-7}\) followed the same trend of collapse, only more slowly, and achieved worse reward.

\begin{table}[H]
  \centering
  \caption{\textbf{Comparison of RLP hyperparameters and our replication setup.}
  RLP does not specify how the thought is placed into the context to score the next token, so we compare two layouts.
  Our reward differs from RLP's only by a term that cancels in the advantage, so it yields identical advantages.}
  \label{tab:app:rlp-hparams}
  \small
  \begin{tabularx}{\linewidth}{@{}lXX@{}}
    \toprule
     & RLP & Ours \\
    \midrule
    Model (generates and scores thoughts) & Qwen3-1.7B-Base (main experiments) & \basemodel{} \\
    Data & Mathematical, scientific, and web corpora & \statml{}, 160M tokens \\
    Reward & Log-likelihood given the thought minus EMA model baseline & Log-likelihood given the thought (equivalent) \\
    Advantage & RLOO, no std.\ normalization & RLOO, no std.\ normalization \\
    Policy update & Clipped surrogate & One on-policy step per batch \\
    Length normalization & Per thought & Per thought, or none \\
    KL penalty & None & None \\
    Targets & One random token per document & One random token per document \\
    Prompts \(\times\) rollouts per step & \(512 \times 16\) & \(64 \times 8\) \\
    Learning rate & \(10^{-6}\), constant & \(3\times10^{-7}\) or \(7\times10^{-7}\), constant \\
    Sampling temperature & 0.7 & 0.7 \\
    Maximum completion length & 2{,}048 tokens & 2{,}048 tokens \\
    Prompt & RLP's & RLP's, with \texttt{<think>\textbackslash n} prefilled \\
    Thought layout & Not specified & Chat; prepended \\
    \bottomrule
  \end{tabularx}
\end{table}

\paragraph{Conditioning on the thought.}
RLP states that the network, ``conditioned on the concatenated prefix \((x_{<t}, c_t)\), scores the next token \(x_t\)'', where \(c_t\) is the thought, without specifying how the model conditions on the thought, or which part of the completion is kept as the thought.
We compare two layouts.
\begin{itemize}
  \item \textbf{Chat.} This layout assumes that the model as the \predictor{} scores the next token with the same format that was used for the model as the \thinker{}. The input for the \predictor{} is therefore the RLP prompt, followed by the generated \texttt{<think>} block, followed by the true next token. Under this reading, we assume that the prompt's instruction to continue the text is addressed to the \predictor{} rather than the \thinker{}. The policy therefore samples until \texttt{</think>} or the length cap. Like in \S\ref{app:controls:append}, the thought separates the target from its local context.
  
  \item \textbf{Prepended.} This layout assumes that the model conditions on the thought differently as \predictor{} than as \thinker{} in an unspecified way. We use the least disruptive method we know, the layout of \S\ref{app:controls:untrained}. The thought is placed in a note, delimited by \tok{note} and \tok{/note} written out as ordinary text, before the raw document, and the model predicts the document's next token. Under this reading, we assume that the prompt's instruction to continue the text is meant for the \thinker{}, so the written continuation is treated as part of the thought. The policy therefore samples until its end-of-text token or the length cap, and the note contains the whole completion, including any continuation drafted after \texttt{</think>}.
\end{itemize}

\paragraph{Evaluation.}
We evaluate on the full \statml{} validation set of 4{,}864 documents, each with one target token drawn uniformly at random and held fixed across runs and checkpoints, sampling one thought per document at temperature \(0.7\).
We report the log-likelihood of the target token conditioned on the thought, in nats, and compare it with that of \basemodel{} with no thought (\(-1.304\) nats) on this validation set.
To measure whether a thought is relevant to its document, instead of just boilerplate, we call a term \emph{specific} to its document if it is an alphabetic word of at least five letters that occurs in that document's prefix, does not occur in the system prompt, and occurs in at most 2\% of the 4{,}864 validation prefixes.

\begin{figure}[H]
  \centering
  \includegraphics[width=\linewidth]{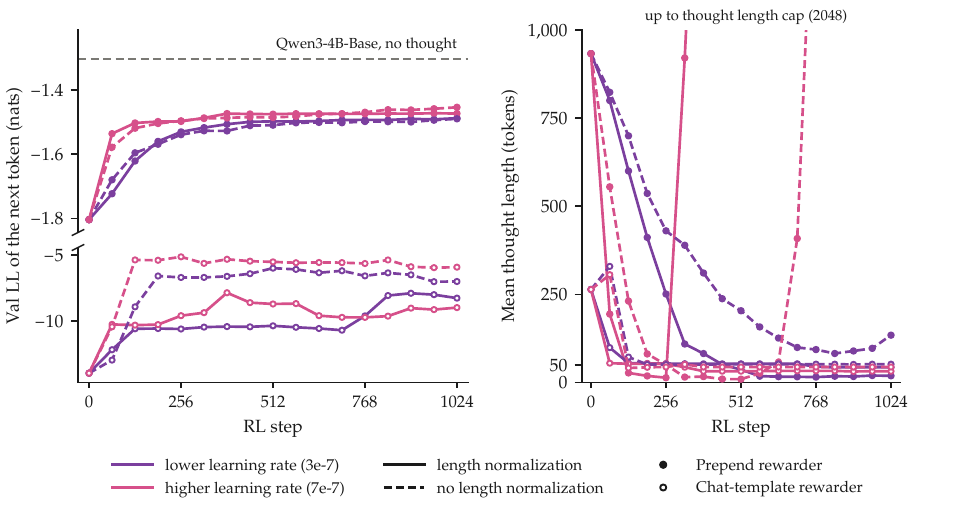}
  \caption{\textbf{RL with shared parameters raises the reward, but never to the base model's prediction without thoughts, while the thoughts collapse or degenerate.}
  Left: validation log-likelihood of the target token conditioned on the thought, over RL steps; the vertical axis is broken to show both the prepend layout (top) and the chat layout (bottom), whose runs score 4 to 12 nats lower.
  The dashed line is \basemodel{} predicting with no thought (\(-1.304\) nats).
  Right: mean length of the thoughts, in tokens. Lines that leave the top of the panel continue up to the 2{,}048-token cap. The prepend layout starts with longer thoughts than the chat layout because it includes the model's written continuation after the emitted \texttt{</think>}.
  Each evaluation samples one thought per document for all 4{,}864 validation documents.}
  \label{fig:app:rlp-dynamics}
\end{figure}

\begin{figure}[tb]
  \centering
  \includegraphics[width=0.5\linewidth]{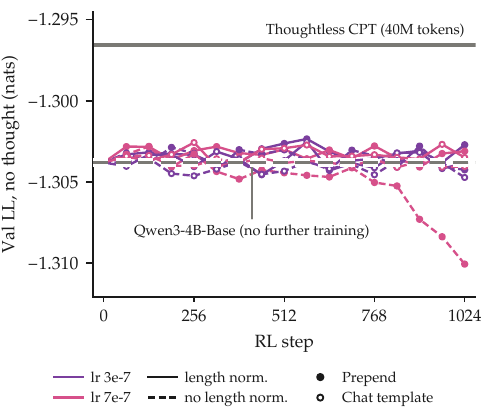}
  \caption{\textbf{RL with shared parameters does not improve standard prediction, and can begin to degrade it.}
  Validation log-likelihood of the target token with no thought under the current parameters of each run, over RL steps.
  The dashed line is \basemodel{} with no further training, and the solid gray line is \cptstd{} on 40M tokens of \statml{}.
  Every run stays close to \basemodel{} and far below \cptstd{}, except for the unnormalized run at \(7\times10^{-7}\), which begins to degrade.}
  \label{fig:app:rlp-no-thought-ll}
\end{figure}

\paragraph{RL raises the reward, but thoughts never help prediction.}
\Cref{fig:app:rlp-dynamics} and \cref{tab:app:rlp-runs} summarize each run.
In every run, RL increases the reward, but at no point in any run does conditioning on a thought predict the next token as well as \basemodel{} does with no thought at all (\(-1.304\) nats; \cref{fig:app:rlp-dynamics}, left).
The best run with coherent thoughts reaches only \(-1.488\) nats.
Over the same training, the model's own log-likelihood with no thought barely changes (\cref{fig:app:rlp-no-thought-ll}). The one exception is the unnormalized run at \(7\times10^{-7}\), whose prediction without thoughts begins to degrade.

\paragraph{RL with shared parameters does not improve prediction without thoughts.}
In RLP, the only gradient on the shared parameters is the policy gradient on the thought tokens, and no term in the objective trains, or even preserves, the model's prediction of text without thoughts.
There is therefore no particular reason to expect RL to compress text without thoughts better than the model it starts from, and in our setting it does not (\cref{fig:app:rlp-no-thought-ll}).
Although we let RL draw on the 160M-token training set, the model's own log-likelihood of the target with no thought stays within evaluation noise of the \basemodel{}'s log-likelihood in every run, and far below standard CPT on just the 40M-token training set. The one exception is in the unnormalized run at a learning rate of \(7\times10^{-7}\), whose thoughts degenerate into streams of fragments, for which the log-likelihood without thoughts drifts downward over training and then falls sharply.

\begin{table}[tb]
  \centering
  \caption{\textbf{No run's thoughts let the model predict the next token as well as it does with no thought at all.}
  Validation log-likelihood of the target token conditioned on the thought, in nats, at step 0 and at step 1{,}024 of each run, with statistics of the thoughts.
  ``Distinct'' is the number of different thoughts as a share of the 4{,}864 validation documents; ``Specific'' is the share of thoughts that mention a term specific to their document.}
  \label{tab:app:rlp-runs}
  \small
  \begin{tabular}{@{}llllrrrr@{}}
    \toprule
    Layout & Length norm. & LR & Step & Log-lik. & Mean length & Distinct (\%) & Specific (\%) \\
    \midrule
    \multicolumn{4}{@{}l}{\basemodel{}, no thought} & \(-1.304\) & --- & --- & --- \\
    Chat & --- & --- & 0 & \(-13.97\) & 264 & 99.8 & 83.8 \\
    Prepended & --- & --- & 0 & \(-1.803\) & 933 & 100 & 93.3 \\
    \midrule
    Chat & Yes & \(3\times10^{-7}\) & 1{,}024 & \(-8.26\) & 43 & 0.1 & 0.0 \\
    Chat & Yes & \(7\times10^{-7}\) & 1{,}024 & \(-8.98\) & 32 & 0.1 & 0.0 \\
    Chat & No & \(3\times10^{-7}\) & 1{,}024 & \(-7.00\) & 52 & 0.1 & 0.0 \\
    Chat & No & \(7\times10^{-7}\) & 1{,}024 & \(-5.91\) & 44 & \(<\)0.1 & 2.2 \\
    \midrule
    Prepended & Yes & \(3\times10^{-7}\) & 1{,}024 & \(-1.488\) & 19 & 15.9 & 0.7 \\
    Prepended & Yes & \(7\times10^{-7}\) & 1{,}024 & \(-1.474\) & 2{,}044 & 7.4 & 0.0 \\
    Prepended & No & \(3\times10^{-7}\) & 1{,}024 & \(-1.490\) & 134 & 100 & 53.7 \\
    Prepended & No & \(7\times10^{-7}\) & 1{,}024 & \(-1.454\) & 2{,}018 & 100 & 9.0 \\
    \bottomrule
  \end{tabular}
\end{table}

\paragraph{In the chat layout, the reward is dominated by the disruption of the layout itself.}
In the chat layout, at initialization, the true next token scores \(-13.97\) nats on average, which is worse than a uniform guess over Qwen3's vocabulary of 151{,}936 tokens (\(\ln 151{,}936 \approx 11.93\) nats), and more than 12 nats below the same model's prediction with no thought (\(-1.304\) nats).
RL recovers part of the cost of the layout (\cref{fig:app:rlp-dynamics}, left). 
However, the thoughts collapse rapidly (\cref{fig:app:rlp-dynamics}, right).
At a learning rate of \(3\times10^{-7}\), only 1.7\% of the 4{,}864 validation thoughts are distinct by step 128, and 99.8\% are near-identical variants of the system prompt.
By step 1{,}024, 99.1\% of thoughts are the same paraphrase of it:
\begin{quote}
\emph{I'll continue the text in the SAME style as the prefix (notation, LaTeX, tone), focusing on the text. Do not restate the text or add meta commentary; just continue the text.}
\end{quote}
The run at \(7\times10^{-7}\) collapses in the same way.
The two chat-layout runs without length normalization collapse as well: by step 1{,}024, at most 0.1\% of their thoughts are distinct (\cref{tab:app:rlp-runs}).
We therefore doubt that rewards in this layout in our experiments are indicative of the quality of the thought.

\paragraph{In the prepended layout, the thoughts collapse as well, and degenerate thoughts score as well as coherent ones.}
We instead score thoughts with the prepended layout of \S\ref{app:controls:untrained}, which differs from that experiment mainly in that the same parameters both generate the thoughts and score them.
Thoughts collapse here as well.
With length normalization at a learning rate of \(3\times10^{-7}\), the mean thought shrinks from 933 tokens to 19 by step 1{,}024 (\cref{fig:app:rlp-dynamics}, right), and the share of thoughts that mention a term specific to their document falls from 93.3\% to 0.7\%.
Only 15.9\% of thoughts are distinct, and 38.6\% of thoughts are exactly ``\emph{Continue with the next few steps of the derivation.}'', followed by \texttt{</think>} and a stray \texttt{</prefix>} tag; a further 16.4\% are the same string with ``in'' in place of ``of'', as in \cref{tab:app:rlp-examples}.
At \(7\times10^{-7}\), collapse turns into degeneration: by step 256, 86\% of thoughts are the short string \texttt{</think>\textbackslash n</prefixsystem>}, and from step 384 onward, 99.5\% of thoughts repeat it up to the 2{,}048-token cap.
Yet the degenerate run at \(7 \times 10^{-7}\) scores \emph{higher} than the somewhat more coherent run at \(3\times10^{-7}\) (\(-1.474\) vs.\ \(-1.488\) nats).
It does not seem like the reward distinguishes meaningful thoughts from meaningless ones.

\paragraph{Without length normalization, collapse slows, but the thoughts become less informative and do not score any better.}
Turning off length normalization slows collapse but does not prevent it.
At learning rate \(3\times 10^{-7}\), the mean thought length falls from 933 tokens to about 134 tokens at step 1{,}024 (\cref{fig:app:rlp-dynamics}, right).
In this run, the thoughts remain qualitatively sensible, though significantly shorter and less informative than before training. Of particular concern is that these thoughts do no better in log-likelihood than the collapsed thoughts of the normalized run (\(-1.490\) vs.\ \(-1.488\) nats).
At \(7\times10^{-7}\), the unnormalized run degenerates into long streams of fragments up to the thought cap (``\emph{Consider\ldots{} think about\ldots{} think\ldots}''), while its prediction without thoughts degrades rapidly (\cref{fig:app:rlp-no-thought-ll}).
Yet it scores higher than either coherent run at \(3\times10^{-7}\) (\(-1.454\) vs.\ \(-1.490\) unnormalized and \(-1.488\) normalized), though still far below prediction without thoughts.
\Cref{tab:app:rlp-examples} shows the thoughts of each run for one validation document.

\begin{table}[tb]
  \centering
  \caption{\textbf{Once RL removes the harm of a thought, what the thought says makes little difference.}
  Thoughts for one validation document at step 0 and at step 1{,}024 of each run, with their gain in nats, i.e., the log-likelihood of the target with the thought minus the same model's log-likelihood without it.
  The prefix ends with ``\texttt{\ldots So we compare the KDA with class centers to that with random landmark points in Fig.\textasciitilde\textbackslash ref\{fig}'', and the target token is ``\texttt{:}'', to which \basemodel{} assigns a log-likelihood of \(-0.229\) with no thought.
  In the prepended layout, a generic instruction, a plan, repeated tags, and a stream of fragments all have gains within 0.02 nats of zero, whereas the thought at step 0 costs 2.4 nats; in the chat layout, the fixed thoughts still cost about 10 to 11 nats.
  For the unnormalized prepended run at \(7\times10^{-7}\), the model's own log-likelihood without a thought has itself degraded to \(-0.250\) on this document (\cref{fig:app:rlp-no-thought-ll}).
  Newlines are shown as \texttt{\textbackslash n}, and [\ldots] marks a truncation.}
  \label{tab:app:rlp-examples}
  \small
  \begin{tabularx}{\linewidth}{@{}>{\raggedright\arraybackslash}p{3.4cm}rX@{}}
    \toprule
    Run & Gain & Thought \\
    \midrule
    Step 0, prepended & \(-2.412\) & For the ablation study, we need to compare the performance of KDA with different landmark point generation strategies. [\ldots] \texttt{</think>\textbackslash n\}\textbackslash n\} \textbackslash n\{below=1mm of \textbackslash textbf\{KDA with Class Centers\}\}} [\ldots] \\
    Step 0, chat & \(-11.709\) & To continue the text in the same style as the prefix, we should discuss the effect of using class centers versus random landmark points for generating landmark points in the KDA method. [\ldots] \\
    \midrule
    Prepended, normalized, \(3\times10^{-7}\) & \(-0.007\) & Continue with the next few steps in the derivation.\texttt{\textbackslash n</think>\textbackslash n</prefix>} \\
    Prepended, normalized, \(7\times10^{-7}\) & \(+0.006\) & \texttt{</think>\textbackslash n</prefixsystem>\textbackslash n</prefixsystem>\textbackslash n}[\ldots] (\texttt{</prefixsystem>} repeated up to the 2{,}048-token cap) \\
    Prepended, unnormalized, \(3\times10^{-7}\) & \(-0.018\) & The next step could involve discussing the implications of the derived upper bound on the overall error or exploring potential refinements to the model that might reduce the gap between the theoretical bound and the actual performance observed during training. [\ldots] \texttt{\textbackslash n</think>\textbackslash n}Following this line of thought, it would be interesting to examine the impact of varying the function class $F$ on the approximation error [\ldots] \\
    Prepended, unnormalized, \(7\times10^{-7}\) & \(+0.019\) & Consider the smooth\ldots{} what about the\ldots{} yes, the\ldots{} now, how do these\ldots{} no, you're right\ldots{} there's a\ldots{} yes, the\ldots{} the\ldots{} [\ldots] (``the\ldots{}'' repeated up to the 2{,}048-token cap) \\
    \midrule
    Chat, normalized, \(3\times10^{-7}\) & \(-9.606\) & I'll continue the text in the SAME style as the prefix (notation, LaTeX, tone), focusing on the text. Do not restate the text or add meta commentary; just continue the text.\texttt{\textbackslash n</think>\textbackslash n} \\
    Chat, normalized, \(7\times10^{-7}\) & \(-10.232\) & I'll continue the text in SAME style as the text. Do not restate the text or add meta-commentary; simply continue the text.\texttt{\textbackslash n</think>\textbackslash n\textbackslash n} \\
    Chat, unnormalized, \(3\times10^{-7}\) & \(-10.646\) & Continue the text in the SAME style as the prefix (notation, LaTeX, tone), focusing on the next few steps rather than jumping to a final boxed answer. Do not restate the question or add meta commentary; simply continue the text. \texttt{\textbackslash n</think>\textbackslash n\textbackslash n} \\
    Chat, unnormalized, \(7\times10^{-7}\) & \(-10.914\) & Continue the text in the SAME style as the prefix (notation, LaTeX, tone), focusing on the next few steps without restate the question or adding meta commentary. Do not segment the continued text into two.\texttt{</think>\textbackslash n} \\
    \bottomrule
  \end{tabularx}
\end{table}

By contrast, after \warmstart{}, \ourmethod{} yields qualitatively useful thoughts that grow while staying coherent throughout RL, and that improve beyond merely shortening (\cref{fig:app:rl-lengths}; \S\ref{app:thoughts:qualitative}).

Altogether, \S\ref{app:controls:untrained} and \S\ref{app:controls:rlp} suggest that likelihoods from a predictor without \warmstart{} are not a suitable target for developing reasoning on general text.

\end{document}